\documentclass[sigconf]{acmart}
\AtBeginDocument{%
  }

\setcopyright{none}
\copyrightyear{2027}
\acmYear{2027}
\acmDOI{10.1145/3862868.3871080}
\acmConference[KDD '27]
{The 33rd ACM SIGKDD Conference on Knowledge Discovery and Data Mining}
{August 1--5, 2027}
{San Jose, CA, USA}
\acmISBN{978-1-4503-XXXX-X/2018/06}

\usepackage{algorithm}
\usepackage{algpseudocode}
\usepackage{amsmath}
\usepackage{amsthm}
\newtheorem{assumption}{Assumption}
\usepackage[most]{tcolorbox}
\newtcolorbox{insightbox}{
  colback=black!5,      % 背景色（浅灰）
  colframe=teal!60!black, % 边框色（绿色）
  arc=4pt,              % 圆角
  boxrule=0.8pt,        % 边框线宽
  left=6pt,right=6pt,top=6pt,bottom=6pt % 内边距
}

\begin{document}

\title{Causal Subgraph Identification with Minimal Assumptions: A Unified Principle for Graph Generalization}

\author{Yang Qiu}
\orcid{0000-0002-3564-0521}
\email{anders@scut.edu.cn}
\affiliation{%
  \institution{School of Computer Science and Technology, Huazhong University of Science and Technology}
  \city{Wuhan}
  \state{Hubei}
  \country{China}
}

\author{Wei Liu}
\orcid{0000-0002-3871-9454}
\correspondingauthor
\affiliation{%
  \institution{School of Computing, National University of Singapore}
  \city{Singapore}
  \country{Singapore}
}
\email{weiliu87@nus.edu.sg}

\author{Yixiong Zou}
\orcid{0000-0002-2125-9041}
\authornotemark[1]
\affiliation{%
  \institution{School of Computer Science and Technology, Huazhong University of Science and Technology}
  \city{Wuhan}
  \state{Hubei}
  \country{China}
}
\email{yixiongz@hust.edu.cn}

\author{Jun Wang}
\orcid{0000-0002-9515-076X}
\affiliation{%
  \institution{iWudao Tech}
  \city{Nanjing}
  \state{Jiangsu}
  \country{China}
}
\email{jwang@iwudao.tech}

\author{Ruixuan Li}
\orcid{0000-0002-7791-5511}
\authornotemark[1]
\affiliation{%
  \institution{School of Computer Science and Technology, Huazhong University of Science and Technology}
  \city{Wuhan}
  \state{Hubei}
  \country{China}
}
\email{rxli@hust.edu.cn}

\renewcommand{\shortauthors}{Trovato et al.}

\begin{abstract}
Graph Neural Networks have excelled in various web-related graph-based tasks, but their reliance on the i.i.d. assumption limits their robustness in real-world settings. Spurious correlations between non-causal features and labels often hinder their generalization to out-of-distribution environments.
Existing approaches to mitigating spurious correlations typically rely on IRM (Invariant Risk Minimization), which requires additional environment partitioning, while alternative IRM-free methods typically depend on rigorous prior hypothesis and involve analyzing complex dependencies among different components.
To overcome these limitations, we propose a novel approach for disentangling causal subgraphs without relying on strict assumptions.
By revisiting three representative data-generating processes, we uncover a unified causal perspective that non-causal features and labels are \textit{d-separated} when conditioned on causal features. 
This insight establishes a criterion for disentangling causal and non-causal features under milder assumptions than existing approaches: \textbf{once all causal features are identified, the remaining features should be independent of the labels}.
Building on this criterion, our approach disentangles causal and non-causal subgraphs by formulating an optimization objective that minimizes the dependence between unselected features and labels. 
Requiring only minimal assumptions, our method achieves superior generalization across diverse datasets and domains as demonstrated by extensive experiments. \href{https://github.com/anders1123/CIG}{\textcolor{blue}{Code is available here}}.
\end{abstract}

%%
%% The code below is generated by the tool at https://dl.acm.org/ccs/ccs.cfm.
\begin{CCSXML}
<ccs2012>
   <concept>
       <concept_id>10010147.10010257</concept_id>
       <concept_desc>Computing methodologies~Machine learning</concept_desc>
       <concept_significance>300</concept_significance>
       </concept>
 </ccs2012>
\end{CCSXML}

\ccsdesc[300]{Computing methodologies~Machine learning}

\keywords{Graph Neural Networks,
Out-of-Distribution Generalization,
Subgraph Discovery}

\received[accepted]{14 November 2026}

\maketitle

\section{Introduction}
Graph Neural Networks (GNNs) have demonstrated exceptional performance in various web-related graph tasks~\cite{kipfSemiSupervisedClassificationGraph2017, velickovicGraphAttentionNetworks2018, xuHowPowerfulAre2018}. However, they typically assume that training and test data are independent and identically distributed (I.I.D), an assumption often misaligned with real-world scenarios, leading to significant performance degradation when test data environments differ from the training data~\cite{huOpenGraphBenchmark2020a, guiGOODGraphOutofDistribution2022}, which motivates research on the out-of-distribution (OOD) problem for graphs, focusing on how to endow GNNs with the ability to generalize to out-of-distribution scenarios and maintain robustness in previously unseen environments.

\begin{figure}[t]
    \centering{\includegraphics[width=1\columnwidth]{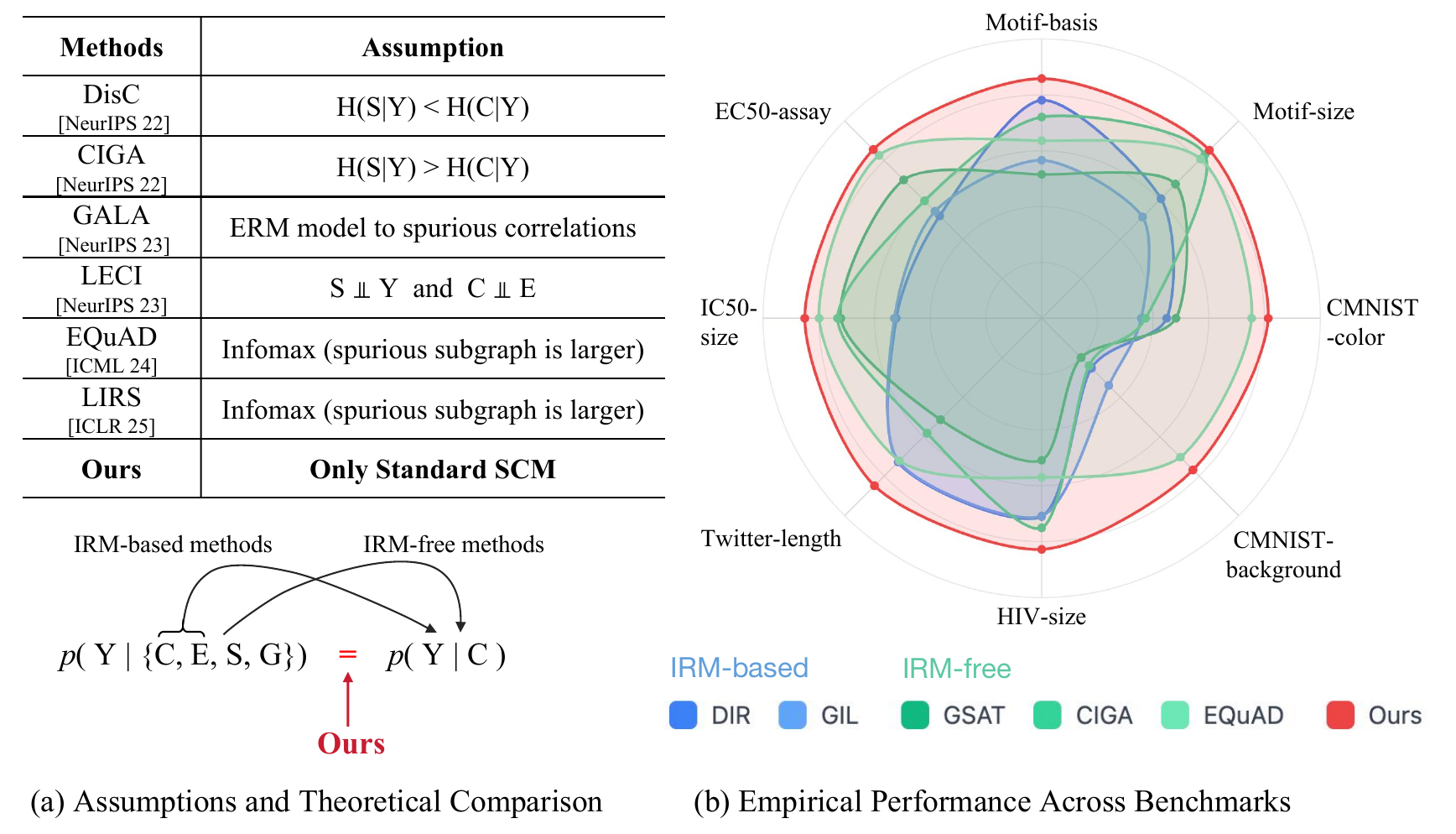}}
    \caption{(a) Current IRM-based methods seek invariance between \(C\) (causal) and \(E\) (environment), and IRM-free methods typically aim to recover causal features from the complex joint distribution involving \(C\), \(E\), \(S\) (non-causal), \(Y\) (label), and \(G\) (input) or their subsets. Such approaches always depend on strong hypotheses that hold only in specific scenarios. In contrast, we establish a unified  causal criterion: once \(C\) is given, \(S\) and \(Y\) become conditionally independent—in other words, any \(S\) exerts no influence on \(Y\). This criterion relies on milder assumptions than existing approaches and possesses broader generality, (b) thereby achieving more robust generalization across datasets and domains than existing methods.}
    \label{fig:compareirm}
    \Description{Hello World.}
    \end{figure}
Across out-of-distribution scenarios, concept shift is especially problematic as it arises when the relationship between features and labels (i.e., the concept distribution, $P(Y|X)$) changes between the training and test datasets. 
This shift leads to a mismatch in the model's understanding of how features relate to labels.
For instance, in image classification~\cite{arjovskyInvariantRiskMinimization2020}, cows may often appear with grass and camels with deserts in the training set, but such correlations may vanish in the test set. Similar patterns occur in graph molecular data~\cite{debnathStructureactivityRelationshipMutagenic1991a}, where cyclic structures frequently co-occur with toxic functional groups, despite no direct causal relation between the ring structure and toxicity. Such correlations, where non-causal features align with labels, are termed \textbf{spurious correlations}.

Effectively addressing spurious correlations hinges on the accurate disentanglement of causal and non-causal features. 
To this end, many methods adopt invariant learning under the Invariant Risk Minimization (IRM) framework, which identifies features invariant across environments while suppressing spurious ones that vary. However, obtaining environment annotations is often costly~\cite{guiGOODGraphOutofDistribution2022}, and prior work shows that without auxiliary information, it is theoretically impossible to infer a sample's environment~\cite{linZINWhenHow2022,chenDoesInvariantGraph2023}.

These limitations have motivated alternative approaches that bypass the IRM framework to uncover causal features and mitigate spurious correlations. However, as shown in Figure \ref{fig:compareirm} (a), current methods typically rely on stringent prior hypotheses, which do not always hold in real-world scenarios.
For example, CIGA~\cite{chenLearningCausallyInvariant2022} and DisC~\cite{fanDebiasingGraphNeural2022} make opposite assumptions about the relative conditional entropy of causal and spurious subgraphs; GALA~\cite{chenDoesInvariantGraph2023} assumes that Empirical Risk Minimization (ERM) is more prone to learning spurious correlations; and EQuAD~\cite{yaoEmpoweringGraphInvariance2024} together with LIRS~\cite{yaoLearningGraphInvariance2024} rely on the \textit{biased infomax} principle, which presumes the spurious subgraph is always larger than the causal one. Overall, these methods rely on restrictive assumptions that may not hold in practice, which fundamentally constrains their generality and real-world applicability.

In this work, we seek to disentangle causal from non-causal features to mitigate spurious correlations in a more general manner.
By modeling the data-generating process of three representative types of concept shift via structural causal models (SCMs), we theoretically establish that spurious correlations between non-causal features and the label \(Y\) are entirely attributable to the \textit{backdoor} path mediated by the causal features.
This pattern reveals a unified causal perspective over the three typical regimes: \textbf{once all causal features are identified, the remaining features should be independent/\textit{d-separated} from the labels}, which provides a principled conditional independence criterion for disentangling causal and non-causal features.
To illustrate it more intuitively, we refer to the examples in Figure~\ref{fig:concept_shift} (c), showing that once the causal features (object or functional groups in image/molecular) are given, the non-causal features (backgrounds or cyclic structures) become independent of the label, exemplifying  that neither the choice of background nor the presence of cyclic structures in scaffold should affect the label.
As shown in Figure \ref{fig:compareirm}(b), compared with existing IRM-free approaches relying on restrictive method-specific or data-specific hypotheses, our perspective operates under a \textit{minimal} set of standard assumptions and avoids complex constraints or intricate dependency analyses.

Based on this insight, we are inspired to formulate a novel objective for identifying causal subgraphs: by minimizing the dependence between the residual subgraph and the label \(Y\), all causal features are theoretically guaranteed to be extracted into the candidate subgraph.
Leveraging this objective, we develop a novel framework for causal subgraph discovery and prediction. Compared to existing methods, our approach is more effective and broadly applicable,
achieving better generalization across diverse datasets and domains.
Overall, the principal contributions of this work are as follows:

\begin{figure}[t]
    \centering{\includegraphics[width=1\columnwidth]{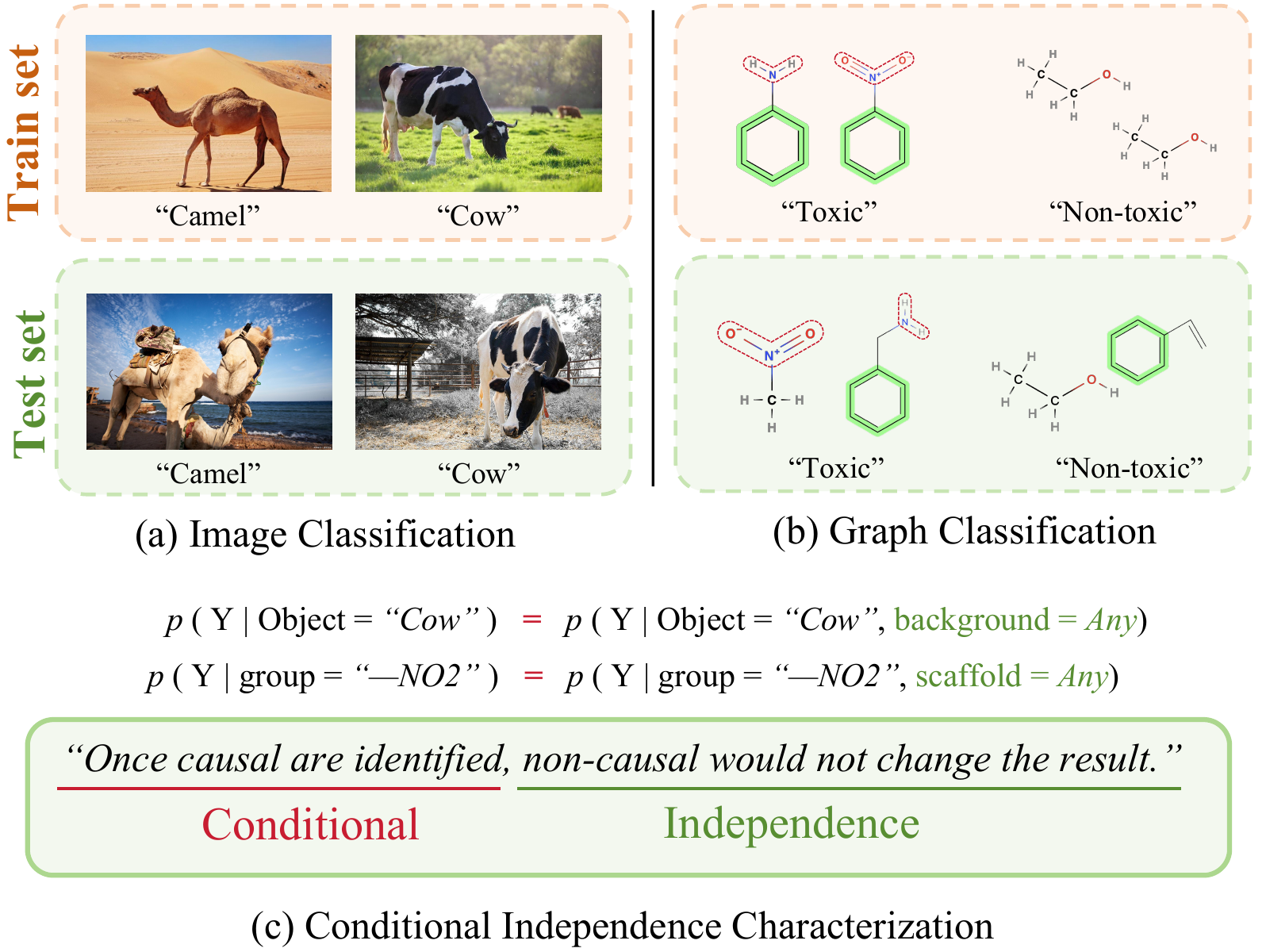}}
    \caption{(a) and (b) illustrate examples of spurious correlations in concept shift. In image classification, cows often appear with grassy backgrounds and camels with desert backgrounds in the training set, but this correlation may weaken in the test set. Similarly, in graph classification, cyclic structures frequently coexist with toxic groups like \(-NO2\) or \(-NH2\), despite no direct causal relation between the scaffold structure and toxicity.
    (c) Once the causal features (e.g., animal objects or toxic groups) are identified and conditioned on, the remaining parts such as backgrounds or scaffolds no longer affect the label (being \textit{d-separated}), which provides an criterion for uncovering causal features and mitigate spurious correlations under mild assumptions.}
    \label{fig:concept_shift}
    \Description{Concept shift in image and graph classification. (a) In image classification, cows often appear with grassy backgrounds and camels with desert backgrounds in the training set, but this correlation may weaken in the test set. (b) In graph classification, cyclic structures frequently coexist with toxic groups like -NO2 or -NH2, despite no direct causal relation between the ring structure and toxicity.}
    \end{figure}

\(\bullet\) We formally establish a unified causal perspective across three typical concept shift regimes: non-causal features and labels are \textit{d-separated}/independent conditioned on causal features, providing an criterion for causal subgraph discovery under mild assumptions.

\(\bullet\) We propose a simple yet innovative method, termed \textbf{CIG}   (\textbf{C}onditional \textbf{I}ndependence Guided \textbf{G}raph Generalization), which introduces a non-causal disentangling objective for causal subgraph discovery based on the Causal Independence Criterion, offering a more general and effective solution.

\(\bullet\) We perform comprehensive experiments on 14 widely used benchmarks, demonstrating that our approach achieves superior generalization across diverse domains.

\section{In-Depth Exploration of Spurious Correlations}

\subsection{Preliminaries}
\label{sec:preliminaries}
\textbf{Notations:}
Let \(G := (\mathcal{V}, \mathcal{E})\) be an undirected graph with \(n\) nodes and \(m\) edges, represented by its adjacency matrix \(A\) and node feature matrix \(X \in \mathbb{R}^{n \times d}\) with \(d\) feature dimensions. We write \(G_c\) and \(G_s\) for the invariant (causal) and spurious subgraphs of \(G\).
\(g_{\theta}: \mathcal{G} \mapsto \mathcal{G}\) and \(h_{\phi}: \mathcal{G} \mapsto \mathcal{Y}\) denote the subgraph extractor and predictor with parameter \(\theta,\phi\) respectively, and \(Z\) represents the extracted subgraph \(Z\) given by \(Z= g_\theta (G)\). \(\widehat{Y}_Z\) is the predicted label given by \(\widehat{Y}_Z = h_{\phi} (Z)\) while \(Y\) is the true label. We denote the training and testing set as \(\mathcal{D}_{tr} = \{G^e\}_{e \in \mathcal{E}_{tr}},\mathcal{D}_{te} = \{G^e\}_{e \in \mathcal{E}_{te}},\mathcal{E}_{tr} \neq \mathcal{E}_{te}\).

\textbf{Problem Definition:}
Random train–test splits assume i.i.d. data, but real-world variations in collection environments and processing methods often violate this assumption. Splitting can result in distributional differences between the training and test sets. The out-of-distribution problem refers to the situation where the test set is drawn from a distribution different from the training set.

In this study, we focus on OOD generalization in graph classification. 
Given a collection of graph datasets \(\mathcal{D} = \{G^e\}_{e \in \mathcal{E}_{tr} \subseteq \mathcal{E}_{all}}\), the objective of OOD generalization on graphs is to learn an optimal GNN model \(f^{*}(\cdot): \mathcal{G} \rightarrow \mathcal{Y}\) with data from training environments \(\mathcal{D}_{tr} = \{G^e\}_{e \in \mathcal{E}_{tr}}\) that effectively generalizes across all (unseen) environments:
\begin{equation}
    f^*(\cdot) \;=\; \arg\min_{f}\;\sup_{e\in \mathcal{E}_{all}} \;\mathcal{R}(f \mid e),
\label{eq:mutual_information}
\end{equation}
where
\(
\mathcal{R}(f \mid e)
 \;=\;\mathbb{E}_{G,Y}^{e}\bigl[\ell\bigl(f(G),\,Y\bigr)\bigr]
\)
is the risk of predictor \(f(\cdot)\) in environment \(e\)
, and \(\ell(\cdot,\cdot)\)
% :\mathcal{Y}\times \mathcal{Y}\to \mathbb{R}_{+}\) 
denotes the loss function. 
Specifically, \(f(\cdot) = g_\theta \circ h_\phi\) in subgraph-based methods.

\textbf{Data Generating Process}
\label{sec:data_generation}
% A clear grasp of the data generation mechanism is essential for addressing OOD challenges~\cite{kaurModelingDataGeneratingProcess2024}. 
% Accordingly, we begin by formalizing our target problem via assumptions on structure distribution shifts, grounded in causal principles and the underlying data‐generation process.
in our work follows prior study~\cite{chenDoesInvariantGraph2023, guiJointLearningLabel2023, liLearningInvariantGraph2022, miaoInterpretableGeneralizableGraph2022,yaoEmpoweringGraphInvariance2024, yaoLearningGraphInvariance2024} and is founded on Structural Causal Models~\cite{petersCausalInferenceUsing2016a}, which elucidate how latent factors give rise to observable graph properties. We model graph creation via a function \(f_{\mathrm{gen}}: \mathcal{Z} \to \mathcal{G}\).
where \(\mathcal{Z}  \subseteq \mathbb{R}^n\) is the latent space and \(\mathcal{G}\) the space of graphs. Under this SCM perspective, generation decomposes into three stages—first producing the causal subgraph \(G_c\), then the spurious subgraph \(G_s\), and finally the full observed graph \(G\):
\begin{equation}
    \label{eq:data_generation}
        G_c \;:=\; f_{\mathrm{gen}}^{G_c}(C),
        \quad
        G_s \;:=\; f_{\mathrm{gen}}^{G_s}(S),
        \quad 
        G \;:=\; f_{\mathrm{gen}}^{G}(G_c,\,G_s),
\end{equation}
Let \(C\) and \(S\) be latent codes for causal and spurious factors. The observed graph G splits into a causal subgraph \(G_c\) (from \(C\)) and a spurious subgraph \(G_s\)(from \(S\)). \(C\) drives the target \(Y\), while \(S\) vary across environments.

\textbf{Distributional Shift}
can lead to performance degradation of the model on the test set. Depending on the type of the shift, it can be categorized into concept shift, covariate shift, prior shift, etc~\cite{quinonero-candelaDatasetShiftMachine2022}.
Covariate shift refers to the change in the distribution \(P(X)\) between the training and test splits, whereas concept shift refers to the change in the conditional distribution \(P(Y\mid X)\). These two shift types typically call for different methodologies. In this study, we focus on concept shift, which often engenders \textit{spurious correlations} between non-causal features and labels. These correlations can be easily exploited by models as the \textit{shortcut}~\cite{wuDiscoveringInvariantRationales2021}, critically degrading model performance and hindering generalization~\cite{changInvariantRationalization2020, duLessLearnShortcut2023}. This correlation is prevalent in various real-world scenarios.
For example, in Figure \ref{fig:concept_shift}, the frequent co-occurrence of cyclic structures with toxic functional groups induces spurious correlations that models can exploit as shortcuts, thereby hindering their ability to learn the true causal relationships.

\subsection{Unified Perspective on spurious correlation}
\label{sec:spurious_correlation}
As illustrated by the data generation process in Section \ref{sec:data_generation}, the observed graph \(G\) is generated from the causal subgraph \(G_c\) and the spurious subgraph \(G_s\) (here we disregard the effects of noise and other irrelevant
factors \(N\), i.e., \(G \;:=\; f_{\mathrm{gen}}^{G}(G_c,\,G_s,N)\)).
Spurious correlations refer to the \textbf{statistical} correlations that arise between non-causal features \(G_s\) and the label \(Y\) in the training set; these correlations are not causal and should not exist in testing data.
\begin{figure}[ht]
    \centering
    \centerline{\includegraphics[width=0.8\columnwidth]{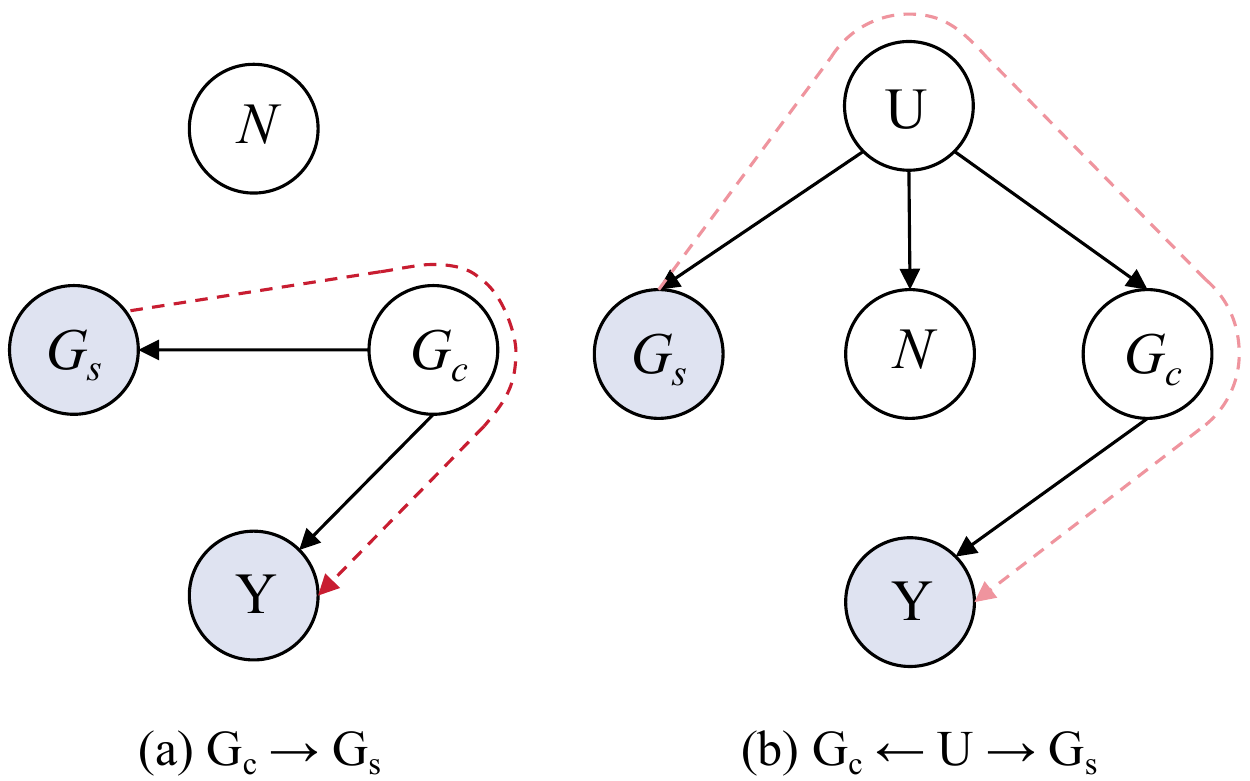}}
    \caption{Two SCMs leading to spurious correlations. Black arrows denote direct causal causes, while red arrows indicate the spurious correlation introduced via \textit{backdoor} paths.}
    \label{fig:pgm}
    \Description{Note: Black arrows denote direct causal causes, while red arrows indicate the spurious correlation introduced via \textit{backdoor} paths.}
    \end{figure}

To further investigate the underlying mechanisms of spurious correlations, we analyze the relationships among \(G_c\), \(G_s\), and the label \(Y\). Following prior work, assuming that \(G_c\) is the sole cause of \(Y\) and ignoring any descendants of \(Y\), the data generation process can manifest three canonical patterns between \(G_s\) and \(G_c\):
(1) \(G_c \perp G_s\);
(2) \(G_c \to G_s\);
(3) There exists an unobserved confounder \(U\) induces \(G_c \leftarrow U \to G_s\).
See Appendix  for the corresponding examples.
We then examine how each of these scenarios gives rise to spurious correlations:

\textbf{(1) \(G_c \perp G_s\):} When \(G_c\) and \(G_s\) are independent, since \(G_c\) is the sole direct cause of \(Y\) and is independent of \(G_s\), it follows that \(G_s\) and \(Y\) are independent. Under these conditions, no spurious correlation arises between \(G_s\) and \(Y\), in line with the data-generation assumptions of most datasets. For example, in the Motif dataset, the base graph and motif are randomly connected.

\textbf{(2) \(G_c \to G_s\):} In this scenario, the \textit{fork} structure in the \textit{backdoor} path \(G_s \leftarrow G_c \rightarrow Y\) gives rise to a statistical spurious correlation between \(G_s\) and \(Y\). This phenomenon can be observed in many datasets and real-world scenarios. For example, in molecular toxicity prediction, chemists often first synthesize epoxide‐bearing compounds(\(G_c\)) to confer bioactivity and then introduce tert‐butyl substituents(\(G_s\)), thereby creating a spurious association between the tert‐butyl group and toxicity(\(Y\)).

\textbf{(3) \(G_c \leftarrow U \to G_s\):} In this case, the presence of an unobserved \textit{confounder} \(U\) induces a spurious correlation between \(G_s\) and \(Y\). This scenario is particularly common in real-world datasets, where the data generation process is often influenced by hidden factors. For instance, in the molecular toxicity prediction task, the presence of a nitro group (\(G_c\)) may be associated with the presence of other ester structures(\(G_s\)) due to environmental or unobservable influences (\(U\))(such as originating from aromatic compounds). However, these structures are not inherently causative of toxicity. As a result, \(G_s\) can become associated with \(Y\) through a \textit{backdoor} path (\(G_s\leftarrow U \rightarrow G_c \rightarrow Y\)), leading to spurious correlations.

The above analysis reveals that both structure \(G_c \to G_s\) and structure \(G_c \leftarrow U \to G_s\) induce spurious correlations between \(G_s\) and \(Y\). We employ Structural Causal Model~\cite{pearlCausalityModelsReasoning2000} to depict these two forms of spurious correlation in Figure \ref{fig:pgm}. Then we can induce a unified causal principle behind these two scenarios:

\begin{definition}
    \label{def:d_separation}
    \textbf{d-separation Perspective on Spurious Correlation} Under the causal models in Figure \ref{fig:pgm}, the spurious correlations between non-causal features \(G_s\) and labels \(Y\) are entirely attributable to the \textit{backdoor} path mediated by the causal features \(G_c\). Consequently, we say that \(G_s\) and \(Y\) are \textit{d-separated} by \(G_c\).
\end{definition}

This perspective guarantees that once all causal features are identified, the remaining features should exhibit independence from the labels, which offers a verifiable conditional independence characterization of the separation between causal and non-causal features. Notably this independence property also holds in Case (1) where \(G_c \perp G_s\), as no \textit{backdoor} path exists between \(G_s\) and \(Y\). Refer to Appendix \ref{apdx:d_separation} for details about \textit{d-separation}.

\subsection{Disentangling Causal and Spurious Features}
\label{sec:disentangling}
To effectively disentangle causal features from spurious features, it is essential to identify appropriate conditions that eliminate the correlation between $X_s$ and $Y$ through the \textit{backdoor} path \(G_s \leftarrow G_c \rightarrow Y\) and $X_s\leftarrow U\rightarrow X_c\rightarrow Y$. In causal theory, \textit{d-separation} serves as a fundamental criterion for determining conditional independence~\cite{pearlProbabilisticReasoningIntelligent1988}. We revisit the subgraph selection process. Let \(Z\) denote the selected candidate causal subgraph and $Z^-$ represent the remaining part of the graph ($Z^- = G\backslash Z$).
% Ideally, the subgraph we extract should be purely causal, i.e., \(Z=G_c\).
According to Definition \ref{def:d_separation} and the principle of \textit{d-separation}, once all causal features are identified, the remaining features should exhibit independence from the labels. Then we have:

\begin{lemma}
\label{lemma:sufficiency}
    \textbf{Sufficiency.} If the complementary subgraph $Z^-$ and the target label $Y$ are d-separated by the selected candidate subgraph \(Z\), then all direct causal features in the genuine causal subgraph $G_c$ must be included in \(Z\):
    \begin{equation}
        Z^- \text{ and } Y \text{ are d-separated by } Z \Longrightarrow G_c \subseteq Z.
    \end{equation}
\end{lemma}

\begin{lemma}
\label{lemma:necessity}
    \textbf{Necessity.} If $G_c$ is the only direct cause of $Y$ and all genuine causal subgraph $G_c$ are included in \(Z\), then $Z^-$ and $Y$ should be d-separated by \(Z\):
    \begin{equation}
        Z^- \text{ and } Y \text{ are d-separated by } Z \Longleftarrow  G_c \subseteq Z.
    \end{equation}
\end{lemma}

The proofs of Lemma \ref{lemma:sufficiency} and Lemma \ref{lemma:necessity} are provided in Appendix \ref{apdx:proof_lemma}.
With these two lemmas, we then have the following Causal Independence Criterion:

\begin{insightbox}
\begin{theorem}
\label{theorem:d_sep}
    \textbf{Causal Independence Criterion:}
    All genuine causal subgraph $G_c$ are included in \(Z\) if and only if $Z^-$ and $Y$ are d-separated by \(Z\):
    \begin{equation}
        Z^- \text{ and } Y \text{ are d-separated by } Z \Longleftrightarrow  G_c \subseteq Z.
    \end{equation}
\end{theorem}
\end{insightbox}

Theorem \ref{theorem:d_sep} indicates that once the selected candidate subgraph \(Z\) and the remaining $Z^-$ satisfies the conditional independence $Z^-\perp Y\mid Z$, \textbf{the genuine causal subgraph is guaranteed to be contained within $Z$}.
This implies that by imposing sufficient penalties on the dependency between  $Z^-$  and $Y$ conditioned on \(Z\), all causal subgraphs $G_c$ can be effectively included in \(Z\). This insight motivates us to design a novel optimization objective to contain the causal subgraph:

\textbf{Causal subgraph disentangling objective:}
\begin{equation}
    \label{eq:opt_criterion}
    Z^* = \text{argmin} \quad \mathcal{D} (Z^-,Y\mid Z)
\end{equation}

$\mathcal{D}$ is a metric measuring dependence. For capturing nonlinear dependencies, measures such as Mutual Information (MI)~\cite{shannonMathematicalTheoryCommunication1948} and Hilbert-Schmidt Independence Criterion (HSIC)~\cite{grettonMeasuringStatisticalDependence2005} can be utilized.

\subsection{Comparison with current perspectives}
\label{sec:comparison}

Theorem \ref{theorem:d_sep} provides a theoretical foundation for identifying causal subgraphs without relying on IRM constraints. This insight opens up new avenues for developing methods that can effectively disentangle causal and spurious features. Several recent studies have explored this direction, proposing IRM-free approaches for causal subgraph discovery. However, these methods often rely on stringent prior assumptions, as shown in Figure \ref{fig:compareirm} (a). More specifically, they typically assume that either the causal subgraph or the spurious subgraph is more complex or informative, which may not always hold in practice. For instance, CIGA~\cite{chenLearningCausallyInvariant2022} assume that the spurious subgraph has a larger entropy conditioned on the label than the causal subgraph, i.e., \(H(S \mid Y) > H(C \mid Y)\), while DisC~\cite{fanDebiasingGraphNeural2022} make the opposite assumption. GALA~\cite{chenDoesInvariantGraph2023} assumes that the assistant model is more prone to learning spurious correlations.
LECI~\cite{guiJointLearningLabel2023} introduces two causal independence properties, \(E \perp C\) and \(S \perp Y\), for causal and spurious subgraphs discovery. However, these properties do not necessarily hold in the case of concept shift.
EQuAD~\cite{yaoEmpoweringGraphInvariance2024} and LIRS~\cite{yaoLearningGraphInvariance2024} rely on the \textit{biased infomax} principle, which assumes that the spurious subgraph is always larger than the causal subgraph.
This reliance on prior knowledge can limit the applicability of these methods in real-world scenarios where such information is not readily available. In contrast, our approach does not require any prior assumptions about the relative complexity or informativeness of the causal and spurious subgraphs, making it more versatile and broadly applicable.

\section{Methodology}
\label{sec:methodology}
\subsection{Operationalizing Disentangling Objective}
Theorem \ref{theorem:d_sep} established that identifying all causal features is equivalent to ensuring that the remaining features are independent of the label when conditioned on the selected subgraph,  
which provides a theoretical basis for disentangling causal and spurious features without reliance on restrictive premises.
This insight motivates us to design an optimization objective that minimizes the dependence between the \textit{unselected} features and the labels conditioned on the selected subgraph, as expressed in Equation \ref{eq:opt_criterion}. 

However, directly optimizing the objective in Equation \ref{eq:opt_criterion} presents two main challenges:
(1) The real distribution of \(p(Y|Z)\) and \(p(Y|G)\) is inaccessible, making it difficult to compute the dependence metric \(\mathcal{D} (Z^-,Y\mid Z)\) directly.
(2) The subgraph extractor and predictor are interdependent, as the predictor's performance relies on the quality of the extracted subgraph, while the extractor's optimization depends on the predictor's ability to estimate the conditional distributions. 
To address these challenges, we propose a practical method to approximate the objective in Equation \ref{eq:opt_criterion} in the next section.
To achieve the objective in Equation \ref{eq:opt_criterion}, we can rewrite $Z^-\perp Y \mid Z$ based on the property of conditional independence in \ref{theorem:d_sep}:
\begin{equation}
    Z^-\perp Y \mid Z \Longleftrightarrow  p(Y|Z) = p(Y|Z,Z^-)
\end{equation}
With $p(Y|Z^-,Z) = p(Y|G)$, we can conclude that this conditional independence holds if and only if the divergence between the two distributions is zero:
\begin{equation}
    \label{eq:divergence}
    Z^-\perp Y \mid Z \Longleftrightarrow KL(p(Y|Z), p(Y|G)) = 0
\end{equation}

$KL$ represents the Kullback-Leibler (KL) divergence. Then we can reformulate the disentangling objective in as minimizing the divergence between the two conditional distributions:
\begin{equation}
    \label{eq:kl}
    \min_{Z} KL(p(Y|Z), p(Y|G))
\end{equation}

\subsection{Application to causal subgraph discovery}
\begin{figure}[ht]
    \vspace{-8pt}
    \centering
    \includegraphics[width=1\columnwidth]{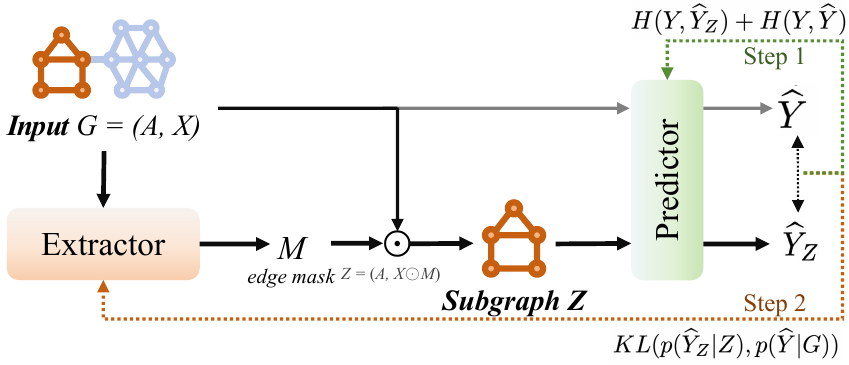} % Reduce the figure size so that it is slightly narrower than the column. Don't use precise values for figure width.This setup will avoid overfull boxes.
    \caption{The basic framework of CIG. During training, two distinct optimization objectives are used to separately update the parameters of the extractor and the predictor. In the inference phase, the predictor generates the final predicted label $\widehat{Y}_Z$ based on the subgraph \(Z\) selected by the extractor.}
    \label{fig:framework}
    \Description{The basic framework of CIG. During training, two distinct optimization objectives are used to separately update the parameters of the extractor and the predictor. In the inference phase, the predictor generates the final predicted label $\widehat{Y}_Z$ based on the subgraph \(Z\) selected by the extractor.}
\end{figure} 

\label{sec:implement_details}
\textbf{Framework}
The framework of CIG is presented in Figure~\ref{fig:framework}.
Denoting the input graph as \(G = (A,X)\), where \(A\) is the adjacency matrix and \(X\) represents node attributes. The subgraph extractor \(g_{\theta}: \mathcal{G} \mapsto \mathcal{G}\) is tasked with selecting the optimal subgraph \(Z\) from the input graph. We employ the Graph Isomorphism Network (GIN) as the backbone of the extractor and predictor. Specifically, the subgraph extractor generates a representation for each node:
\begin{equation}
    H_G = g_\theta(G) \in \mathbb{R}^{n \times d'}
\end{equation}
\(d'\) is the representation feature dimension. For each edge \(e = (i, j)\), the representation of node \(i\) and node \(j\) are concatenated and transformed to get the importance score of the edge:
\begin{equation}
    M_{ij} = \sigma(\text{MLP}_1([H_i \| H_j])), \quad \forall e = (i, j) \in G
\end{equation}
\begin{equation}
    \label{eq:subgraph}
    Z=(A_c,X),\footnote{We do not impose any restrictions on the node attributes \( X \) because nodes with all edges masked will be excluded from the GNN's message-passing process.} \quad where \quad A_c = \operatorname{Top}_{r}( M \odot A)
\end{equation}
Here \(\operatorname{Top}_{r}(\cdot)\) selects the top \(r\) edges with the highest importance scores like in previous work~\cite{liLearningInvariantGraph2022}. \(r\) is a predefined sparsity hyperparameter.
The extracted subgraph \(Z\) is then fed into the predictor \(h_\phi\) to make representations and final predictions:
\begin{equation}
    H_Z = \text{READOUT}(h_\phi(Z)) \in \mathbb{R}^{d'},
    \quad
    \widehat{Y}_Z = \text{MLP}_2(H_Z)
\end{equation}

\textbf{Optimization:}
Guided by the objective function in Equation \ref{eq:kl}, the causal subgraph can be totally extracted by optimizing the conditional independence objective. 
Since the real distribution of $p(Y|Z)$ and $p(Y|G)$ in Equation \ref{eq:kl} is unavailable, we approximate it by the predictor. Specifically, denoting $\widehat{Y}$ and $\widehat{Y}_Z$ as the output of the input $G$ and \(Z\) respectively($\widehat{Y}=h_{\phi}(G), \widehat{Y}_Z=h_{\phi}(Z)$), we approximate $p(Y|Z)$ with $p(\widehat{Y}_Z|Z)$ by minimizing the cross-entropy $H(Y,\widehat{Y}_Z)$ and approximate $p(Y|G)$ with $p(\widehat{Y}|G)$ by minimizing the cross entropy $H(Y,\widehat{Y})$. We then reformulate the objective of Equation \ref{eq:kl} into the following practical scheme:
\begin{equation}
    \begin{aligned}
    \label{eq:final_opt}
    \textbf{Extractor:} &
    \quad
    \mathcal{L}_{\theta} = KL(p(\widehat{Y}_Z|Z), p(\widehat{Y}|G)) + \lambda \mathcal{L}_\text {ent}\\
    \textbf{Predictor:} &
    \quad
    \mathcal{L}_{\phi} = {[H(Y,\widehat{Y}_Z) + H(Y,\widehat{Y})]}, \\
    \textbf{s.t., } &
    \quad
    Z = g_\theta(G),
    \widehat{Y}=h_{\phi}(G), \widehat{Y}_Z=h_{\phi}(Z)
    \end{aligned}
\end{equation}

It should be noted that the term $H(Y,\widehat{Y}_Z)$ here is solely used to assist the predictor in estimating the real distribution $p(Y|Z)$, instead of drive the model to approximate \(p(Y|C)\) (which does not update the parameters of the extractor).

Since Theorem~\ref{theorem:d_sep} only guarantees causal-feature containment, i.e., \(G_c\subseteq Z\), the selected subgraph may still include redundant non-causal structures. We therefore introduce the \(Top-r\) operation to restrict the subgraph size.
We also adopt the entropy term from prior work~\cite{yingGNNExplainerGeneratingExplanations2019a, luoParameterizedExplainerGraph2020a} to encourage the confident edge selection. \[\mathcal{L}_{ent}=-\left[\left(1-M\right) \log \left(1-M\right)+M \log M\right]\]
The coefficient \(\lambda\) is a trade-off balancing parameter.
These two constraints respectively encourage compactness and structural integrity, guiding the model toward learning a compact causal-sufficient subgraph.

In contrast to other IRM-free methods, our method works under mild assumptions, providing a theoretically robust and broadly applicable framework for causal feature identification. Moreover, grounded in causal modeling, it exploits conditional independence to naturally and directly disentangle causal features, thereby resolving spurious correlations without auxiliary assumptions.

\begin{algorithm}[b]
    \caption{Two-stage training of CIG}
    \label{alg:2stage_training}
    \begin{algorithmic}[1]
        \Require Input Graph $G$, labels $Y$
        \Ensure Extractor and Predictor
        
        \State Initialize parameters $\theta$ for Extractor and $\phi$ for Predictor
        
        \While{not converged}
            \  // \textbf{Step 1: Update the Predictor}
            \State Extract rationale subgraph $Z = g_\theta(G)$
            \State Predict label $\widehat{Y}_Z = h_\phi(\hat{G}_c.detach(); \phi)$
            \State Predict label $\widehat{Y} = h_\phi(G; \phi)$
            
            \State Compute loss for Predictor:
            \[
                \mathcal{L}_{\phi} = H(Y, \widehat{Y}_Z) + H(Y, \widehat{Y})
            \]
            \State Update $\phi$ by gradient descent.
            \State // \textbf{Step 2: Update the Extractor}
            \State fix the predictor $h$ with parameters $\phi$ 
            \State Extract rationale subgraph $Z = g_\theta(G)$ again
            \State Compute loss for Extractor:
            \[
                \mathcal{L}_{\theta} = KL(p(\widehat{Y}_Z \mid Z), p(\widehat{Y} \mid G)) + \lambda \mathcal{L}_\text {ent}
            \]
            \State Update $\theta$ by gradient descent and unfreeze \(\phi\).
            
        \EndWhile
        
    \end{algorithmic}
 \end{algorithm}

To avoid reinforcing shortcut features through the full-graph predictor, we adopt an alternating optimization strategy, where the predictor is frozen during extractor updates. Consequently, the extractor can only reduce the KL discrepancy by refining the selected subgraph itself, rather than co-adapting the predictor to shortcut features. The complete training procedure is summarized in Algorithm \ref{alg:2stage_training}.

\begin{table}[t]
    \caption{Results on synthetic dataset Motif in 3 runs. SP Rate refers to spurious correlation probability.}
    \centering
    \resizebox{1.0\columnwidth}{!}{
        \setlength{\tabcolsep}{2pt}
    \begin{tabular}{ccccccc}
    \toprule
    Domain & \multicolumn{5}{c}{basis} & Size \\
    \midrule
    SP Rate & 0.6 & 0.7 & 0.8 & 0.9 & default & default \\
    \midrule
    IRM & 91.85{\scriptsize(0.24)} & 91.25{\scriptsize(0.29)} & 90.48{\scriptsize(0.08)} & 85.38{\scriptsize(0.40)} & 78.67{\scriptsize(0.39)} & 67.11{\scriptsize(1.02)} \\
    ERM & 91.67{\scriptsize(0.02)} & 91.25{\scriptsize(0.39)} & 90.63{\scriptsize(0.16)} & 85.92{\scriptsize(0.21)} & 78.66{\scriptsize(0.22)} & 67.77{\scriptsize(0.36)} \\
    VREX & 91.52{\scriptsize(0.13)} & 91.28{\scriptsize(0.37)} & 90.45{\scriptsize(0.04)} & 85.40{\scriptsize(0.25)} & 79.19{\scriptsize(0.65)} & 68.90{\scriptsize(1.34)} \\
    Coral & 91.68{\scriptsize(0.33)}& 91.12{\scriptsize(0.33)} & 90.50{\scriptsize(0.08)} & 85.75{\scriptsize(0.11)} & 79.51{\scriptsize(0.63)} & 67.57{\scriptsize(1.05)} \\
    DANN & 91.57{\scriptsize(0.05)} & 91.22{\scriptsize(0.22)} & 90.27{\scriptsize(0.14)} & 85.97{\scriptsize(0.51)} & 79.25{\scriptsize(0.67)} & 68.86{\scriptsize(1.52)} \\
    \midrule
    GIL & 89.78{\scriptsize(3.21)} & 80.33{\scriptsize(0.32)} & 78.72{\scriptsize(1.72)} & 69.72{\scriptsize(0.94)} & 68.60{\scriptsize(0.31)} & 48.82{\scriptsize(1.74)} \\
    DIR & 88.70{\scriptsize(2.66)} & 87.82{\scriptsize(1.08)} & 87.43{\scriptsize(1.39)} & 84.80{\scriptsize(2.50)} & 80.20{\scriptsize(2.45)} & 54.96{\scriptsize(3.46)} \\
    GSAT & 74.25{\scriptsize(3.26)} & 72.87{\scriptsize(2.14)} & 68.49{\scriptsize(1.97)} & 66.70{\scriptsize(3.55)} & 65.83{\scriptsize(3.65)} & 59.81{\scriptsize(3.30)} \\
    CIGA & 84.9{\scriptsize(0.37)} & 82.28{\scriptsize(5.96)} & 83.57{\scriptsize(8.83)} & 77.10{\scriptsize(6.41)} & 76.93{\scriptsize(2.34)} & 69.73{\scriptsize(0.49)} \\
    LECI & 92.22{\scriptsize(0.36)} & 89.77{\scriptsize(0.53)} & 89.25{\scriptsize(0.21)}  & 81.05{\scriptsize(0.47)} & 73.43{\scriptsize(2.28)} & 66.50{\scriptsize(1.57)} \\
    iMoLD & 89.27{\scriptsize(0.73)} & 88.46{\scriptsize(0.31)} & 87.11{\scriptsize(0.14)} & 83.44{\scriptsize(0.79)} & 67.10{\scriptsize(0.88)} & 66.48{\scriptsize(1.23)} \\
    EQuAD & 88.74{\scriptsize(0.86)} & 88.29{\scriptsize(0.21)} & 88.21{\scriptsize(0.37)} & 84.22{\scriptsize(0.47)} & 72.37{\scriptsize(0.69)} & 68.32{\scriptsize(0.53)} \\
    LIRS  & 88.97{\scriptsize(0.56)} & 88.94{\scriptsize(0.36)} & 88.89{\scriptsize(0.65)} & 84.74{\scriptsize(0.39)} & 73.15{\scriptsize(1.23)} & 69.34{\scriptsize(0.47)} \\
    UIL  & 87.63{\scriptsize(0.53)} & 88.91{\scriptsize(0.29)} & 88.83{\scriptsize(0.74)} & 84.77{\scriptsize(0.47)} & 79.54{\scriptsize(1.31)} & 69.57{\scriptsize(0.53)} \\
    PrunE  & 90.45{\scriptsize(0.55)} & 90.76{\scriptsize(0.74)} & 89.25{\scriptsize(0.93)} & 87.63{\scriptsize(0.78)} & 77.63{\scriptsize(1.74)} & 67.84{\scriptsize(0.76)} \\
    \midrule
    \rule{0pt}{2ex}
    %\textbf{MGR}(ours) & \textbf{92.45 (0.44)} & \textbf{92.38 (0.44)} & \textbf{92.53 (0.63)} & \textbf{90.5 (0.97)} & \textbf{83.27 (0.17)} & \textbf{71.04 (0.31)} \\
    \textbf{CIG} & \textbf{92.55}{\scriptsize(0.14)} & \textbf{92.13}{\scriptsize(0.44)} & \textbf{91.93}{\scriptsize(0.61)} & \textbf{91.75}{\scriptsize(0.92)} & \textbf{84.36}{\scriptsize(0.49)} & \textbf{71.23}{\scriptsize(0.56)} \\
    \bottomrule
    \end{tabular}
    }
                \vspace{-16pt}
    \label{tab:eval_motif}
    \end{table}

\section{Experiments}
\subsection{Datasets, Metrics and Baselines}
\textbf{Datasets and Metrics.}
We adopt two widely used benchmarks for graph OOD generalization—GraphOOD~\cite{guiGOODGraphOutofDistribution2022} and DrugOOD~\cite{jiDrugOODOutofDistributionOOD2022}, across seven datasets: Motif, CMNIST, HIV, SST2, and Twitter from GraphOOD, and EC50 and IC50 from DrugOOD. These datasets span synthetic, superpixel, molecular, and text graphs. 
For concept shift in graph data, the label \(Y\) can be correlated with various domains at both the structural and feature levels (referred to as structural shift and feature shift). Therefore, we use the synthetic Motif-OOD dataset to evaluate our method's ability to handle structural shifts and the semi-synthetic CMNIST dataset to assess its capability in addressing feature shifts. Additionally, we employ real-world datasets, including the text-based graph datasets SST2 and Twitter, as well as the molecular dataset HIV, IC50 and EC50, to evaluate the effectiveness of our method in real world scenarios.
The training set exhibits a strong correlation between labels and domains by selective splitting to create statistical correlations between unrelated (spurious) domain features and labels, the validation set has relatively weaker correlations, and the test set contains no spurious correlations. 
ROC-AUC metric is used for the binary classification dataset and Accuracy for the others.
We run experiments 3 times with different random seeds, select models based on the validation performance and report the mean and standard deviations on the test set.
Refer to the Appendix \ref{apdx:dataset} for more details about the datasets.

\textbf{Baselines.}
Following \cite{guiJointLearningLabel2023}, we employ GIN for both the extractor and predictor, and retain the original learning-rate and batch-size settings reported in the paper. We compare our method with several competitive baselines, including empirical risk minimization (ERM), four traditional out-of-distribution (OOD) baselines including IRM~\cite{arjovskyInvariantRiskMinimization2020}, VREx~\cite{kruegerOutofDistributionGeneralizationRisk2021}, and Coral~\cite{sunDeepCORALCorrelation2016}, and eight graph-specific OOD baselines including IRM-based methods DIR~\cite{wuDiscoveringInvariantRationales2021}, GIL~\cite{liLearningInvariantGraph2022}, iMoLD~\cite{zhuangLearningInvariantMolecular2023}
and IRM-free methods CIGA~\cite{chenLearningCausallyInvariant2022}, GALA~\cite{chenDoesInvariantGraph2023}, LECI~\cite{guiJointLearningLabel2023}, EQuAD~\cite{yaoEmpoweringGraphInvariance2024}, LIRS~\cite{yaoLearningGraphInvariance2024}, UIL, PrunE as well as interpretable graph rationalization method GSAT~\cite{miaoInterpretableGeneralizableGraph2022}. Refer to Appendix \ref{apdx:baselines_details} for details about baselines. 

\subsection{Dealing with Spurious Correlation}
We evaluate on the synthetic Motif dataset—three motif structures (house, cycle, crane) grafted onto three base graphs (wheel, tree, ladder). In the basis and size domains, the labels exhibit statistical spurious correlations with the type of the base graph and the size of the base graph, respectively. 
The results are summarized in Table \ref{tab:eval_motif}. It can be observed that as the strength of spurious correlations increases, models are more likely to exploit these statistical correlations as \textit{shortcuts}, leading to gradual performance degradation. Nevertheless, our method consistently outperforms all baselines across all settings, while exhibiting the smallest performance drop. Under the strongest default spurious correlation setting (training set ratios of (0.99, 0.97, 0.95), with the validation and test sets set to 0.7 and 0, respectively), our approach still surpasses state-of-the-art methods by 4.16\% on the basis domain and 1.5\% on the size domain, demonstrating its effectiveness in extracting causal features and mitigating the impact of spurious correlations.

\subsection{Dealing with Real-world Datasets}

\begin{table}[t]
    \caption{Results on semi-synthetic and real-world datasets.}
    \centering
    \resizebox{1\columnwidth}{!}{
        \setlength{\tabcolsep}{2pt}
    \begin{tabular}{ccccccc}
    \toprule
    Dataset & \multicolumn{2}{c}{CMNIST} & \multicolumn{2}{c}{HIV} & SST2 & Twitter \\
    \midrule
    Domain & color & background & scaffold & size & length & length \\
    \midrule
    IRM & 42.68{\scriptsize(0.53)} & 32.00{\scriptsize(0.18)} & 70.89{\scriptsize(1.08)} & 72.48{\scriptsize(1.25)} & 73.89{\scriptsize(1.72)} & 48.15{\scriptsize(0.82)} \\
    ERM & 43.45{\scriptsize(0.22)} & 32.05{\scriptsize(0.27)} & 67.72{\scriptsize(1.08)} & 71.34{\scriptsize(3.42)} & 72.44{\scriptsize(0.91)} & 43.75{\scriptsize(0.68)} \\
    VREX & 42.74{\scriptsize(0.33)} & 32.27{\scriptsize(0.77)} & 68.85{\scriptsize(1.04)} & 67.13{\scriptsize(6.95)} & 72.50{\scriptsize(0.81)} & 50.85{\scriptsize(1.29)} \\
    Coral & 42.95{\scriptsize(0.46)} & 31.17{\scriptsize(0.23)} & 71.27{\scriptsize(0.59)} & 70.40{\scriptsize(3.49)} & 73.05{\scriptsize(0.57)} & 49.27{\scriptsize(1.13)} \\
    DANN & 43.44{\scriptsize(0.73)} & 31.79{\scriptsize(0.55)} & 71.74{\scriptsize(1.68)} & 66.38{\scriptsize(7.13)} & 73.75{\scriptsize(0.69)} & 51.5{\scriptsize(0.64)} \\
    \midrule
    GIL & 23.98{\scriptsize(2.32)} & 24.16{\scriptsize(2.13)} & 67.17{\scriptsize(0.95)} & 71.17{\scriptsize(1.42)} & 73.77{\scriptsize(0.42)} & 52.43{\scriptsize(1.29)} \\
    DIR & 30.07{\scriptsize(5.81)} & 17.93{\scriptsize(3.17)} & 71.85{\scriptsize(1.12)} & 71.20{\scriptsize(5.20)} & 69.73{\scriptsize(3.05)} & 52.49{\scriptsize(2.74)} \\
    GSAT & 32.28{\scriptsize(0.92)} & 14.20{\scriptsize(0.38)} & 70.84{\scriptsize(0.14)} & 67.17{\scriptsize(7.39)} & 73.64{\scriptsize(0.87)} & 47.33{\scriptsize(0.52)} \\
    CIGA & 25.01{\scriptsize(1.40)} & 17.08{\scriptsize(4.04)} & 71.81{\scriptsize(1.82)} & 72.02{\scriptsize(2.87)} & 65.75{\scriptsize(2.66)} & 48.97{\scriptsize(2.54)} \\
    GALA & 44.57{\scriptsize(0.49)} & 43.88{\scriptsize(0.36)} & 71.47{\scriptsize(1.23)} & 70.25{\scriptsize(3.21)} & 76.45{\scriptsize(0.98)} & 52.14{\scriptsize(0.67)} \\
    LECI & 50.61{\scriptsize(0.73)} & 50.98{\scriptsize(0.44)} & 68.65{\scriptsize(1.18)} & 54.02{\scriptsize(2.23)} & 76.25{\scriptsize(0.83)} &51.72{\scriptsize(0.74)} \\
    iMoLD & 49.63{\scriptsize(0.42)} & 49.72{\scriptsize(0.36)} & 72.04{\scriptsize(0.34)} & 67.87{\scriptsize(0.82)} & 72.39{\scriptsize(0.41)} & 50.34{\scriptsize(1.65)} \\
    EQuAD & 50.49{\scriptsize(0.68)} & 49.97{\scriptsize(0.36)} & 72.18{\scriptsize(0.37)} & 68.41{\scriptsize(0.13)} & 69.34{\scriptsize(0.54)} & 52.33{\scriptsize(0.71)} \\
    LIRS  & 51.08{\scriptsize(0.29)} & 50.32{\scriptsize(0.37)} & 72.46{\scriptsize(0.72)} & 68.69{\scriptsize(0.88)} & 69.79{\scriptsize(0.36)} & 53.46{\scriptsize(1.82)} \\
    UIL  & 49.84{\scriptsize(0.34)} & 47.21{\scriptsize(0.77)} & 71.45{\scriptsize(0.96)} & 67.34{\scriptsize(0.23)} & 71.07{\scriptsize(0.44)} & 52.65{\scriptsize(0.93)} \\
    PrunE  & 52.37{\scriptsize(0.58)} & 51.65{\scriptsize(0.72)} & 72.03{\scriptsize(0.43)} & 69.73{\scriptsize(0.79)} & 72.39{\scriptsize(1.01)} & 53.17{\scriptsize(1.54)} \\
    \midrule
    % \textbf{DSE}(ours) & \textbf{54.26 (1.23)} & \textbf{55.84 (1.73)} & \textbf{73.18 (1.13)} & \textbf{73.25 (2.64)} & \textbf{79.21 (1.36)} & \textbf{57.32 (1.33)} \
    \textbf{CIG} & \textbf{54.53}{\scriptsize(1.47)} & \textbf{54.59}{\scriptsize(0.89)} & \textbf{72.81}{\scriptsize(4.66)} & \textbf{73.56}{\scriptsize(1.48)} & \textbf{79.98}{\scriptsize(1.36)} & \textbf{55.38}{\scriptsize(1.04)} \\
    \bottomrule
    \vspace{-25pt}
    \end{tabular}
    }
    \label{tab:eval_good}
    \end{table}

To assess our method in real world scenarios, we conducted experiments on the semi-synthetic CMNIST dataset and on real-world benchmarks from GraphOOD and DrugOOD (Tables \ref{tab:eval_good} and \ref{tab:eval_dood}). On the SST2, Twitter, and HIV benchmarks, CIG outperforms the strongest competing baselines by 3.53, 1.92, 0.35, and 1.08 percentage points on SST2-length, Twitter-length, HIV-scaffold, and HIV-size, respectively. Moreover, our method still achieves state-of-the-art performance on DrugOOD, which encompasses both covariate and concept shifts, with up to a 1.17 \% improvement over prior models.

These results also illustrate that CIGA, which assume that \(H(S \mid Y) > H(C \mid Y)\) across all datasets, fail to achieve consistently strong performance across all benchmarks. LECI cannot be applied to DrugOOD since the required environment annotations are unavailable. GALA presumes that ERM is more prone to learning spurious features, but experiments indicate that ERM achieves even superior performance compared to some OOD methods in several scenarios. Overall, our approach, free from restrictive assumptions, achieves the best performance across all scenarios, demonstrating its superior generalization compared to state-of-the-art approaches.

\subsection{Further Empirical Validation}
\subsubsection{Ablation Study}
To validate the effectiveness of our proposed causal criterion and methodology, we conducted ablation studies on both the synthetic Motif dataset and the real-world HIV-scaffold and SST2 dataset. The experimental results are presented in Table \ref{tab:ablation}.
To demonstrate the effectiveness of our proposed approach, we replaced the optimization objective of Equation \ref{eq:final_opt} with the commonly used objective of Equation \ref{eq:mutual_information}, which  only focuses on maximizing the mutual information between the subgraph and the label (\(maximizing\, \{ I(Z;Y)\}\) i.e. Only MI in the Table). Under this setting, we performed only a single backpropagation without employing the two-stage training strategy, as the predictor was no longer required to approximate the real distribution $p(Y|Z)$ and $p(Y|G)$. We also compare our criterion with maximizing mutual information of the extracted causal subgraphs and labels while minimizing non-causal features (\(maximizing\, \{ I(Z;Y)-I(Z^-;Y)\}\) i.e. MI+NMI in the Table). The experimental results in Table \ref{tab:ablation} demonstrate that, compared to using only the mutual information constraint, our method exhibits superior generalization, which strongly validates its effectiveness in mitigating spurious correlations.

\begin{table}[t]
    \caption{Results on DrugOOD in 3 rounds.}
    \vspace{-8pt}
    \centering
    \resizebox{1\columnwidth}{!}{
        \setlength{\tabcolsep}{2pt}
    \begin{tabular}{ccccccc}
        \toprule
        Dataset & \multicolumn{3}{c}{IC50} & \multicolumn{3}{c}{EC50} \\
        \midrule
        Domain & scaffold & size & assay & scaffold & size & assay \\
        \midrule
        ERM   & 68.79{\scriptsize(0.47)} & 67.50{\scriptsize(0.38)} & 71.63{\scriptsize(0.76)} & 64.98{\scriptsize(1.29)} & 65.10{\scriptsize(0.38)} & 67.39{\scriptsize(2.90)} \\
        IRM   & 67.22{\scriptsize(0.62)} & 61.58{\scriptsize(0.58)} & 71.15{\scriptsize(0.57)} & 63.86{\scriptsize(1.36)} & 59.19{\scriptsize(0.83)} & 67.77{\scriptsize(2.71)} \\
        Coral & 68.36{\scriptsize(0.61)} & 64.53{\scriptsize(0.32)} & 71.28{\scriptsize(0.91)} & 64.83{\scriptsize(1.64)} & 58.47{\scriptsize(0.43)} & 72.08{\scriptsize(2.80)} \\
        VREx  & 67.32{\scriptsize(0.53)} & 63.47{\scriptsize(0.41)} & 70.53{\scriptsize(0.86)} & 63.63{\scriptsize(0.96)} & 59.89{\scriptsize(0.41)} & 69.28{\scriptsize(2.34)} \\
        \midrule
        DIR   & 66.33{\scriptsize(0.65)} & 62.92{\scriptsize(1.89)} & 69.84{\scriptsize(1.41)} & 63.76{\scriptsize(3.22)} & 61.56{\scriptsize(4.23)} & 65.81{\scriptsize(2.93)} \\
        GIL   & 65.38{\scriptsize(0.72)} & 63.06{\scriptsize(1.92)} & 69.71{\scriptsize(1.63)} & 62.56{\scriptsize(3.84)} & 61.73{\scriptsize(3.36)} & 66.84{\scriptsize(2.27)} \\
        GSAT  & 66.45{\scriptsize(0.50)} & 66.70{\scriptsize(0.37)} & 70.59{\scriptsize(0.43)} & 64.25{\scriptsize(0.63)} & 62.65{\scriptsize(1.79)} & 73.82{\scriptsize(2.62)} \\
        CIGA  & 69.14{\scriptsize(0.70)} & 66.92{\scriptsize(0.54)} & 71.86{\scriptsize(1.37)} & 67.32{\scriptsize(1.35)} & 65.65{\scriptsize(0.82)} & 69.15{\scriptsize(5.79)} \\
        LECI  & / & / & / & / & / & / \\
        iMoLD & 68.84{\scriptsize(0.58)} & 67.92{\scriptsize(0.43)} & 72.11{\scriptsize(0.51)} & 67.79{\scriptsize(0.88)} & 67.09{\scriptsize(0.91)} & 77.48{\scriptsize(1.70)} \\
        EQuAD & 69.27{\scriptsize(0.86)} & 68.19{\scriptsize(0.24)} & \textbf{73.26}{\scriptsize(0.47)} & 68.12{\scriptsize(0.48)} & 66.37{\scriptsize(0.64)} & 79.36{\scriptsize(0.73)} \\
        LIRS  & 69.78{\scriptsize(0.41)} & 68.32{\scriptsize(0.33)} & 72.56{\scriptsize(0.83)} & 68.17{\scriptsize(0.46)} & 67.23{\scriptsize(0.54)} & 79.46{\scriptsize(1.58)} \\
        \midrule
        \textbf{CIG} & \textbf{69.94}{\scriptsize(0.26)} & \textbf{69.17}{\scriptsize(0.41)} & 72.33{\scriptsize(0.54)} & \textbf{68.76}{\scriptsize(1.23)} & \textbf{68.21}{\scriptsize(0.15)} & \textbf{80.63}{\scriptsize(1.31)} \\
        \bottomrule
    \end{tabular}}
    \vspace{-10pt}
    \label{tab:eval_dood}
    \end{table}

Additionally, we conducted experiments on models without the sparsity constraint \(\operatorname{Top}_{r}(\cdot)\) in Equation \ref{eq:subgraph} and without the entropy constraint \(\mathcal{L}_\text {ent}\) in Equation \ref{eq:final_opt}. These results highlight the necessity of the two regularization constraints on the subgraph, which play a crucial role in guiding the model to identify the optimal causal subgraph. Specially, the entropy constraint is particularly crucial for the model to capture the interconnection of the subgraph, while the sparsity constraint is essential for the model to extract a succinct
and compact subgraph while filtering out non-causal features.
Compared with other optimization objectives, our Causal Subgraph Disentangling Objective guides the model to effectively extract causal subgraphs through the lens of conditional independence, thereby preventing spurious correlations of non-causal features from misleading the model. Specifically, only optimizing subgraph mutual information \(I(Z;Y)\) does not impose any additional constraints on non-causal features, while the term \(I(Z^{-}; Y)\) in MI+NMI likewise fails to eliminate the impact of statistical correlations between non-causal features and the label.

\subsubsection{Robustness to Independence Criterion Guidance}
Noting that the learning of the predictor is entirely guided by the KL term, the quality of the KL guidance significantly affects the optimization direction of the subgraph extractor. To quantify the robustness of our method to the independence criterion guidance, we conduct a biased test on noisy labels, where we randomly flip the label Y used to construct the KL target with probability \(p ( p\in\{0,0.025,0.05\} )\), while keeping the architecture and training protocol unchanged. 

\begin{table}[t]
    \caption{Biased Test: randomly flipping label $Y$ with probability $p$. KL value denotes the final KL values of Equation \ref{eq:kl}}
    \vspace{-8pt}
\centering
\small
\setlength{\tabcolsep}{6pt}
\begin{tabular}{l l c c c}
\toprule
$p$ & Method & CMNIST-color & HIV-size & SST2-length \\
\midrule
0
 & DIR  & 30.07 & 71.20 & 69.73 \\
 & LECI & 50.61 & 54.02 & 76.25 \\
 & Ours & \textbf{54.53} & \textbf{73.56} & \textbf{79.98} \\
 & KL value & 0.058 & 0.043 & 0.029 \\
\midrule
0.025
 & DIR  & 29.87 {\scriptsize($-0.20$)} & 70.07 {\scriptsize($-1.13$)} & 68.06 {\scriptsize($-1.67$)} \\
 & LECI & 48.34 {\scriptsize($-2.27$)} & 52.51 {\scriptsize($-1.51$)} & 74.98 {\scriptsize($-1.27$)} \\
 & Ours & \textbf{53.56} {\scriptsize($-0.97$)} & \textbf{72.18} {\scriptsize($-1.38$)} & \textbf{78.89} {\scriptsize($-1.09$)} \\
 & KL value & 0.063 & 0.049 & 0.037 \\
\midrule
0.05
 & DIR  & 27.49 {\scriptsize($-2.58$)} & 68.54 {\scriptsize($-2.66$)} & 66.45 {\scriptsize($-3.28$)} \\
 & LECI & 45.25 {\scriptsize($-5.36$)} & 48.43 {\scriptsize($-5.59$)} & 72.59 {\scriptsize($-3.66$)} \\
 & Ours & \textbf{52.07} {\scriptsize($-2.46$)} & \textbf{71.01} {\scriptsize($-2.55$)} & \textbf{77.31} {\scriptsize($-2.67$)} \\
 & KL value & 0.071 & 0.054 & 0.044 \\
\bottomrule
\end{tabular}
\vspace{-18pt}
\label{tab:noisy_kl_test}
\end{table}

Table \ref{tab:noisy_kl_test} reports OOD performance on CMNIST-color, HIV-size, and SST2-length, together with the corresponding KL values. As \(p\) increases, the KL value rises monotonically, confirming progressively corrupted guidance. All methods degrade under noise, yet our method remains comparatively robust, indicate that the objective maintains stable causal-subgraph learning and OOD generalization under non-trivial KL noise.

\textbf{Hyperparameter Stability}

\begin{figure}[t]
    \centering
    \includegraphics[width=0.9\columnwidth]{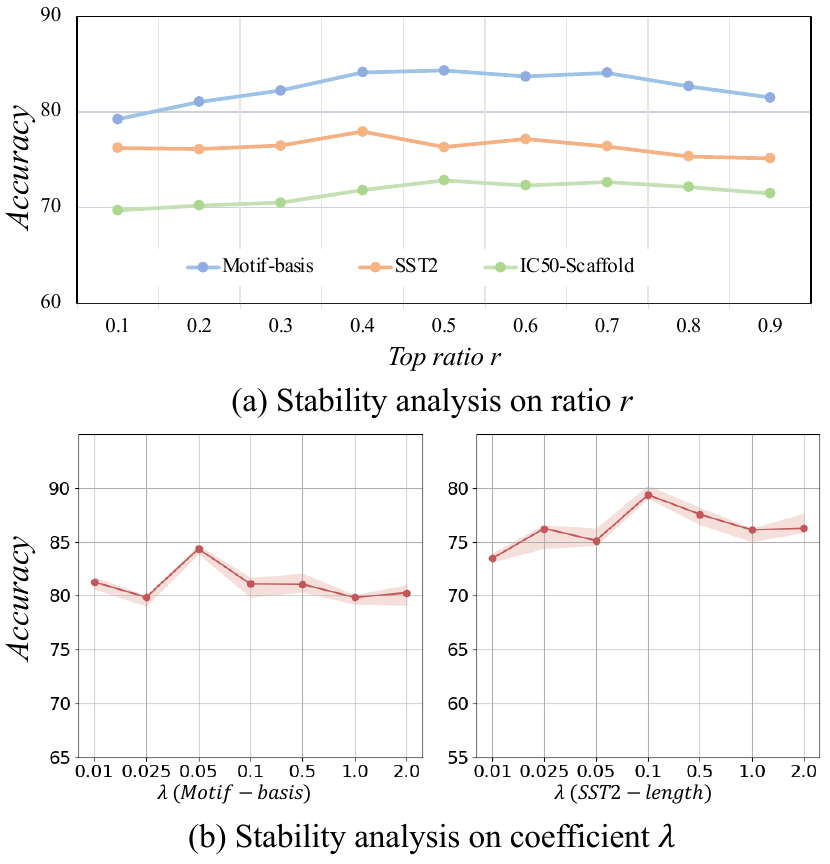} % Reduce the figure size so that it is slightly narrower than the column. Don't use precise values for figure width.This setup will avoid overfull boxes.
            \vspace{-10pt}
    \caption{Stability analysis of the hyperparameter $r$ and $\lambda$.}
    \Description{Stability analysis of the hyperparameter $r$ and $\lambda$.}
                \vspace{-10pt}
    \label{fig_param}
\end{figure}

In our method, parameter selection is considerably easier compared to most previous works. Specifically, although Equation \ref{eq:final_opt} involves two distinct optimization objectives, we decouple them through a two-stage training strategy, separating the optimization processes of the extractor and the predictor. As a result, there is no need for additional coefficients to balance the contributions of these two key objectives, which significantly reduces the complexity of model training. In our method, the only hyperparameters that need to be set are the top ratio $r$ and the edge entropy coefficient $\lambda$. To validate the impact of hyperparameters, we conducted a parameters sensitivity analysis and the experimental results are in Figure \ref{fig_param}.

The experimental results indicate that a higher top ratio of the edges does not necessarily yield better performance, because an excessively large \(r\) may introduce non-causal features. Instead, an appropriately chosen $r$ more effectively uncovers causal features. We recommend setting \(r\) to a default value of 0.5 when the proportion of causal features is unknown, consistent with prior work~\cite{liLearningInvariantGraph2022, miaoInterpretableGeneralizableGraph2022}. Furthermore, the choice of the hyperparameter $\lambda$ has a relatively minor impact on the model's performance, thereby highlighting the robustness and stability of our approach.

\subsubsection{Ground-truth Comparison.}
Additionally, we assessed the accuracy of our method in identifying causal subgraphs on the Motif-basis dataset, with ground-truth subgraph annotations. As shown in Table \ref{tab:motifgt}, subgraphs extracted by CIG align more accurately with (edge) ground-truth, demonstrating that our method steers the model to capture causal subgraph faithfully.

\subsubsection{Efficiency Study.}
We also compared the training and inference time of our method with other baselines on both the Motif-basis and SST2. As shown in Table \ref{tab:efficiency_combined}, our method is more efficient than most graph-specific OOD methods, including IRM-free method LECI and IRM-based method DIR, while achieving superior performance. Although our method is slightly slower than ERM due to the additional subgraph extractor, it is significantly faster than other graph-specific OOD methods that rely on complex invariant learning objectives or adversarial training.
This demonstrates that our method effectively balances efficiency and performance.

More evaluations of backbone comparisons, complicated scenarios and visualization are provided in Appendix \ref{apdx_backbone}, \ref{apdx_complexscm} and \ref{apdx_visual_cases}.

\begin{table}[h]
    \caption{Ablation Study.}
        \vspace{-10pt}
    \centering
    \resizebox{1.0\columnwidth}{!}{
        \setlength{\tabcolsep}{10pt}
    \begin{tabular}{lcccc}
    \toprule
    & \multicolumn{2}{c}{Motif} & \multicolumn{1}{c}{SST2} & \multicolumn{1}{c}{HIV} \\
    \cmidrule(lr){2-3} \cmidrule(lr){4-4} \cmidrule(lr){5-5}
    & basis & size & length & scaffold\\
    \midrule
    ERM & 78.6 & 67.7 & 72.4 & 70.8\\
    w/o \(\operatorname{Top}_{r}(\cdot)\) & 78.4 & 65.2 & 77.7 & 71.9\\
    w/o \(\mathcal{L}_\text {ent}\) & 78.7 & 67.7 & 72.4 & 71.3 \\
    Only MI  & 76.7 & 67.3 & 73.5 & 71.5\\
    MI + NMI   & 74.2 & 65.3 & 65.1 & 70.3\\
    Ours     & \textbf{84.4} & \textbf{71.2} & \textbf{80.0} & \textbf{72.8} \\
    \bottomrule
    \end{tabular}
    }
        \vspace{-8pt}
    \label{tab:ablation}
\end{table}

\begin{table}[h]
    \caption{Results with ground-truth on Motif-basis.}
        \vspace{-10pt}
    \centering
    \resizebox{1\columnwidth}{!}{
        \setlength{\tabcolsep}{15pt}
    \begin{tabular}{ccccc}
        \toprule
        Method & Acc & Recall & Pre & F1 \\
        \midrule
        GIL & 0.892 & 0.40 & 0.72 & 0.514 \\
        GSAT & 0.904 & 0.44 & 0.74 & 0.560 \\
        LECI & 0.916 & 0.49 & 0.76 & 0.603 \\
        \textbf{CIG} & \textbf{0.928} & \textbf{0.55} & \textbf{0.78} & \textbf{0.646} \\
        \bottomrule
    \end{tabular}
    }
    \vspace{-8pt}
    \label{tab:motifgt}
\end{table}

\begin{table}[h]
    \caption{Efficiency comparison (time in seconds).}
        \vspace{-10pt}
    \centering
    \resizebox{1\columnwidth}{!}{
        \setlength{\tabcolsep}{10pt}
    \begin{tabular}{lcccc}
    \hline
    & \multicolumn{2}{c}{Motif-basis} & \multicolumn{2}{c}{SST2} \\
    \cline{2-5}
    Method & Training & Inference & Training & Inference \\
    \hline
    ERM  & 1032 & 1.3  & 1148 & 0.51 \\
    LECI & 3404 & 1.6  & 3973 & 1.43 \\
    DIR  & 3213 & 1.7  & 3472 & 1.62 \\
    \textbf{CIG}  & \textbf{1879} & \textbf{1.61} & \textbf{1944} & \textbf{1.53} \\
    \hline
    \end{tabular}}
        \vspace{-10pt}
    \label{tab:efficiency_combined}
\end{table}

\section{Related Work}
OOD generalization is a critical challenge in graph learning, where models trained on a specific data distribution often fail to generalize well to unseen distributions.
IRM~\cite{arjovskyInvariantRiskMinimization2020}, which seeks to learn causally relevant representations that remain stable across different environments, is widely adopted in graph generalization~\cite{yangLearningSubstructureInvariance2022,zhuangLearningInvariantMolecular2023, liLearningInvariantGraph2022,liDisentangledGraphSelfsupervised2024,wuDiscoveringInvariantRationales2021,liuGraphRationalizationEnvironmentbased2022,chenLearningCausallyInvariant2022}. These methods either depend on provided or predicted environment labels or on specific causal assumptions, which limits their practical applicability.
Although some methods~\cite{yaoLearningGraphInvariance2024,yaoEmpoweringGraphInvariance2024,miaoInterpretableGeneralizableGraph2022,wangGOODATTestTimeGraph2024} extract causal features using Infomax or the Information Bottleneck principles without necessitating environment labels, they only partially address the causal–spurious distinction. 

While several existing approaches also harness causal tools to improve generalization such as~\cite{wuDiscoveringInvariantRationales2021,guiJointLearningLabel2023,chenLearningCausallyInvariant2022}, our method dispenses with prior causal interventions, assumptions, and auxiliary environment labels. These methods and principles typically require satisfying stringent prior assumptions or conditions, which substantially restrict their applicability. In contrast, our proposed conditional-independence criterion in our method is grounded solely in the intrinsic conditional independence among causal features, non-causal features, and the label, thereby conferring strong generality on our approach.
More detailed discussions are included in Appendix \ref{apdx_related_work}.

\section{Conclusion}
In this work, we tackled spurious correlations by disentangling causal from non-causal features. We established the Causal Independence Criterion, showing once causal features are identified, the remaining are d-separated from the labels. Based on the principle, we proposed a simple but effective objective for causal subgraph discovery without environment annotations and restrictive hypotheses. Experiments on diverse benchmarks confirmed our method surpasses existing mthods while achieving robust generalization. 

\begin{acks}
This work is supported by the following: the National Key Research and Development Program of China under grant 2024YFC3307900; the National Natural Science Foundation of China under grants 62376103, 62302184 and 62436003; Major Science and Technology Project of Hubei Province under grant 2025BAB011, 2024BAA008; Hubei Science and Technology Talent Service Project under grant 2024DJC078; Ant Group through CCF-Ant Research Fund; National Natural ScienceFoundation of China under grant 62206102; Key Research and Development Program of Hubei under under grant 2026BEB042; and CCF-Tencent Rhino-Bird Open Research Fund(Grant No. RAGR20260108). 
\end{acks}

\bibliographystyle{ACM-Reference-Format}
\bibliography{reference}

\appendix

\section{D-Separation}
\label{apdx:d_separation}
In a \textbf{Directed Acyclic Graph (DAG)}, \textbf{d-separation} (directional separation) is a graphical criterion used to determine whether two sets of nodes are \textbf{conditionally independent} given a third set of nodes.
\textbf{Formal Definition:}
Let $X$, $Y$, and $Z$ be three disjoint sets of nodes in a DAG. We say that $X$ and $Y$ are \textbf{d-separated} by $Z$ if all paths between any node in $X$ and any node in $Y$ are \textbf{blocked} when conditioning on $Z$.

A path between $X$ and $Y$ is \textbf{blocked} by $Z$ if \textbf{at least one node} on the path satisfies one of the following conditions:

\begin{itemize}
    \item \textbf{Chain or Fork Structures (Non-colliders):}
	\subitem Structure: $A \rightarrow B \rightarrow C$ or $A \leftarrow B \rightarrow C$
	\subitem Blocked if: The middle node $B$ is in the conditioning set $Z$.
	\subitem Interpretation: Conditioning on $B$ blocks the flow of information.
	\item \textbf{Collider Structures:}
	\subitem Structure: $A \rightarrow B \leftarrow C$
	\subitem Blocked if: Neither the collider $B$ \textbf{nor any of its descendants} are in the conditioning set $Z$.
	\subitem Unblocked if: $B$ \textbf{or any of its descendants} are in $Z$.
	\subitem Interpretation: Conditioning on a collider or its descendant opens the path.
\end{itemize}

If all paths between $X$ and $Y$ are blocked by $Z$, then $X$ and $Y$ are conditionally independent given $Z$, denoted as:

\begin{equation}
    X \perp Y \mid Z
\end{equation}

If at least one path is active (not blocked), then $X$ and $Y$ are conditionally dependent given $Z$.

\section{Theoretical Proof of Lemma \ref{lemma:sufficiency} and \ref{lemma:necessity}}
\label{apdx:proof_lemma}
In this section, we provide the theoretical proof of Lemma \ref{lemma:sufficiency} and \ref{lemma:necessity} in Section \ref{sec:disentangling}. The assumptions underlying the data generation process in Section \ref{sec:spurious_correlation} can be formally described as follows: 

\begin{assumption}
\(C\) is the direct cause of \(Y\), i.e., disregarding exogenous noise variables, \(C\) is the sole parent of \(Y\) in the SCM.
\end{assumption}
This assumption is reasonable because, by definition, causal features directly determine the label. 
If additional parents of \(Y\) existed, they would either constitute part of the causal set \(C\) or act as confounders. 
By restricting \(Y\)'s direct causes to \(C\), we obtain a clean separation between causal and non-causal variables, which aligns with the standard causal modeling paradigm.

\begin{assumption}
\(Y\) cannot be a cause of the input \(G\) or any of its components, i.e., there exists no directed path from \(Y\) to any component of \(G\) in the SCM.
\end{assumption}
This assumption is justified because in supervised learning, labels are outcomes \textbf{rather than generative factors} of the input. 
If \(Y\) were allowed to influence \(G\), the data generation process would imply label-dependent inputs, contradicting the natural causal order where features precede labels. 
Thus, excluding such paths ensures consistency with the typical feature-to-label generation mechanism.

With these assumptions, we provide the proofs for Lemma \ref{lemma:sufficiency} and \ref{lemma:necessity} as follows:

\begin{lemma}
    \textbf{Sufficiency.} If the complementary subgraph $Z^-$ and the target label $Y$ are d-separated by the selected candidate subgraph \(Z\), then all direct causal features in the genuine causal subgraph $G_c$ must be included in \(Z\):
    \begin{equation}
        Z^- \text{ and } Y \text{ are d-separated by } Z \Longrightarrow G_c \subseteq Z.
    \end{equation}
\end{lemma}

\begin{proof}
    We will prove this lemma by contradiction.
    Suppose that not all direct causal features in $G_c$ are included in \(Z\).
    That is, assume there exists at least one feature $X \in G_c$ such that:
    \begin{equation}
        X \notin Z \quad \text{and} \quad X \in G_c.
    \end{equation}
    Since $X$ is not in \(Z\), it must be in the complementary subgraph $Z^-$, i.e.
    $X \in Z^-$.
    By definition, $X$ is a direct causal feature of $Y$, which means there exists a direct causal path from $X$ to $Y$, i.e.,
    $X \rightarrow Y$.

    The assumption in the lemma states that $Z^-$ and $Y$ are \textit{d-separated} by \(Z\), which implies that all paths from $Z^-$ to $Y$ must be blocked.
    However, the existence of a direct path $X \rightarrow Y$ contradicts this condition because $X \in Z^-$,
    and $X$ directly influences $Y$, so this path is not blocked by \(Z\), which violates the d-separation condition. 
    This completes the proof. 
\end{proof}

\begin{lemma}
    \textbf{Necessity.} If $G_c$ is the only direct cause of $Y$ and all genuine causal subgraph $G_c$ are included in \(Z\), then $Z^-$ and $Y$ should be d-separated by \(Z\):
    \begin{equation}
        Z^- \text{ and } Y \text{ are d-separated by } Z \Longleftarrow  G_c \subseteq Z.
    \end{equation}
\end{lemma}
\begin{proof}
    To prove the necessity, assume that all direct causal features in the true causal subgraph $G_c$ are included in the selected candidate subgraph \(Z\), i.e., $G_c \subseteq Z$. Since all causal features that directly influence the target $Y$ are contained within \(Z\), any potential backdoor paths from $Z^-$ to $Y$ must pass through these causal features.
    
    By conditioning on \(Z\), all such paths are effectively blocked because the conditioning set covers the true causal pathways. Consequently, no active (unblocked) paths remain between $Z^-$ and $Y$, satisfying the condition for d-separation. Therefore, if $G_c$ is a subset of \(Z\), it necessarily follows that $Z^-$ and $Y$ are d-separated by \(Z\). This completes the proof.
\end{proof}

\section{Graph neural network}
\label{apdx_gnn}
The work of graph neural network mainly depends on two mechanisms: message passing and representation aggregation~\cite{kipfSemiSupervisedClassificationGraph2017}. A graph $G$ can be described as $G = ( V , E )$ with node attribute $X$ and adjacency matrix $A$. Taking the Graph Convolutional Network(GCN)~\cite{kipfSemiSupervisedClassificationGraph2017} as an example, the computation process is as follows: 
\begin{equation}
h_{v}^{k+1}=\sigma\left(\sum_{u \in \mathcal{N}(v)}\left(W^{k} h_{u}^{k} \tilde{A}_{u v}\right)\right)
\end{equation}
where $h_u^k$ is the representation of node $u$ at the $k$ th layer in GCN and $\tilde{A}=\hat{D}^{-\frac{1}{2}} \hat{A} \hat{D}^{-\frac{1}{2}}$ is the normalized adjacency matrix. $\hat{A}=A+I$ is the adjacency matrix of the graph $G$ with self loops added and $\hat{D}$ is a diagonal matrix with $\hat{D}_{i i}=\sum_j \hat{A}_{i j}$. $\mathcal{N}(v)$ denote the neighbors of node $v$ and $W^k$ is the weight matrix to be trained of the $k$-th layer. Eq. (1) represents that node $v$ will collect and aggregate the information of all neighboring nodes, which will be used as the representation of node $v$ in the next layer through the activation function $\sigma(*)$. Nodes’ representation will be used to perform node-level tasks or complete graph-level tasks by using readout functions.

\section{Dataset Details}
\label{apdx:dataset}
\subsection{Graph OOD Benchmark}

\textbf{Motif}
\label{apdx_exp_data_motif}
Specifically, graphs in the GOOD-Motif dataset are generated using five label-irrelevant base graphs (wheel, tree, ladder, star, and path) and three label-determining motifs (house, cycle, and crane). In the basis domain, only three types of base graphs (wheel, tree, and ladder) are used, and each motif is highly correlated to a specific base graph with different correlation rates, i.e., the house-wheel, cycle-tree, and crane-ladder correlations in the training concepts have high probabilities of 0.99, 0.97, and 0.95
(default setting). In the size domain, the size of each base graph is configured to have correlations with the labels.

\textbf{CMNIST} This semi-synthetic dataset contains graphs of handwritten digits transformed from the MNIST database using superpixel techniques. In the color domain, the digits are colored with 10 different colors, where each color is highly correlated with a specific digit label in the training set, while there are weak correlations in the validation set and no correlations in the test set. In the background domain, the backgrounds are colored with 10 different colors.

\textbf{SST2} GOOD-SST2 is a real-world natural language sentiment analysis dataset adapted from \cite{yuanExplainabilityGraphNeural2023}. Each sentence is transformed into a grammar tree graph, where each node represents a word with corresponding word embeddings as node features. The dataset is used for a binary classification task to predict the sentiment of a sentence. Sentence lengths are selected as domains since the length of a sentence should not affect its sentiment polarity.

\textbf{Twitter} Similar to SST2, the GOOD-Twitter dataset is a real-world natural language sentiment analysis dataset adapted from \cite{yuanExplainabilityGraphNeural2023}. It undergoes the same transformation process as SST2, where each sentence is converted into a grammar tree graph. Different from SST2, this dataset presents a three-class classification task.

\textbf{HIV} GOOD-HIV is a small-scale real-world molecular dataset adapted from MoleculeNet\cite{wuMoleculeNetBenchmarkMolecular2018}. The inputs are molecular graphs, where nodes represent atoms and edges represent chemical bonds. The task is to predict whether a molecule can inhibit HIV replication. We design splits based on two domain selections: scaffold and size. The first is the Bemis-Murcko scaffold, which represents the two-dimensional structural base of a molecule. The second is the number of nodes in a molecular graph, an inevitable structural feature of a graph. Both features should not determine the label and therefore can be major sources of distribution shifts.

Specifically, we employ concept shift across all of these datasets.

\subsection{DrugOOD Dataset}
DrugOOD~\cite{jiDrugOODOutofDistributionOOD2022} is a benchmark tailored for evaluating OOD performance in AI-driven drug discovery. It aggregates several real-world bioactivity datasets aimed at predicting drug–protein interactions. Activity labels are provided in two forms—IC50 and EC50—corresponding to the half-maximal inhibitory and effective concentrations.

To create distributional shifts, each dataset is partitioned along three axes:

\(\bullet\)	Assay: groups samples by biological assay, reflecting differences in experimental protocols.

\(\bullet\)	Scaffold: clusters compounds by their core chemical scaffolds, emphasizing structural diversity.

\(\bullet\)	Size: stratifies molecules according to their overall size, highlighting size-dependent properties.

Combining the two activity measures with these three splitting strategies produces six binary classification benchmarks, each tasked with predicting drug-target binding affinity.
Specifically, DrugOOD does not explicitly divide concept shift and covariate shift. Since both shifts are present in its datasets, we evaluate our method directly on the benchmark.

\section{Visualized Cases}
\label{apdx_visual_cases}
\begin{figure*}[ht]
    \centering
    \includegraphics[width=1.8\columnwidth]{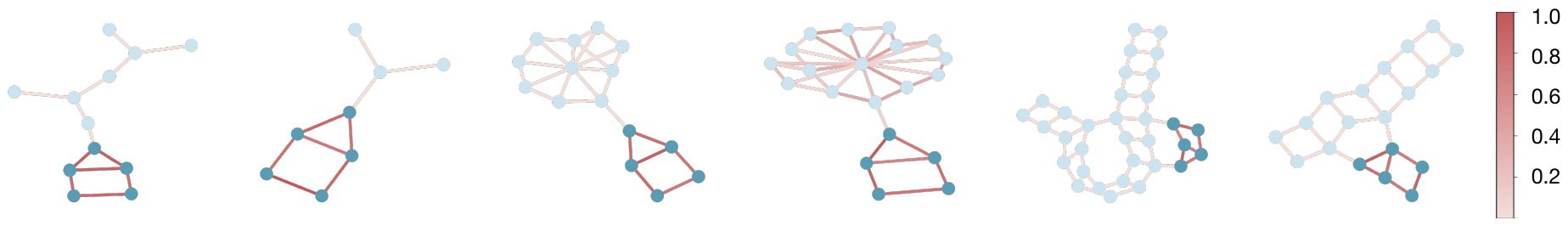} % Reduce the figure size so that it is slightly narrower than the column. Don't use precise values for figure width.This setup will avoid overfull boxes.
    \caption{Visualized cases of the \textit{house} motif on the Motif-basis dataset. Edge shading indicates edge importance. }
    \Description{Visualized cases of the \textit{house} motif on the Motif-OOD dataset with basis domain shift. Dark blue and light blue colors represent the motif nodes and base graph nodes, respectively. The shading of the edges indicates the importance score of each edge generated by the subgraph extractor.}
    \label{fig_cherry}
\end{figure*}
We also present several visualized cases as shown in Figure \ref{fig_cherry}. These examples demonstrate that our method can effectively extract the causal subgraph (Motif) from the input graph rather than selecting spurious factors (basis graphs). This also highlights the inherent interpretability of our approach.

\section{Backbone Compatibility}
\label{apdx_backbone}
Our framework is not tied to a specific backbone, as the proposed framework can be applied to any GNN encoder. We adopt GIN as it is a standard setting in existing works~\cite{guiJointLearningLabel2023,yaoPruningSpuriousSubgraphs2025}, the method is compatible with other architectures like GCN and GAT. We provide additional experiments showing the performance of our method with different backbones in Table \ref{tab:backbone}. The results indicate that our method consistently outperforms the baseline across various backbones, demonstrating its robustness and adaptability to different GNN architectures.
\begin{table}[t]
\centering
\caption{Performance comparison on different backbones (\%).}
\label{tab:backbone}
\setlength{\tabcolsep}{1pt}
\begin{tabular}{lcccccc}
\toprule
Method & Motif-basis & Motif-size & HIV-sca & HIV-size & SST2 & Twitter \\
\midrule
LIRS/GIN & 73.15 & 69.34 & 72.46 & 68.69 & 69.79 & 53.46 \\
Ours/GCN & 81.63 & 69.55 & 70.96 & 70.65 & 75.43 & 53.17 \\
Ours/GAT & 79.47 & 68.79 & 72.03 & 72.85 & 77.87 & 53.27 \\
Ours/GIN & \textbf{84.36} & \textbf{71.23} & \textbf{72.81} & \textbf{73.56} & \textbf{79.98} & \textbf{55.38} \\
\bottomrule
\end{tabular}
\end{table}

\section{Generalization to Complex SCMs}
\label{apdx_complexscm}
Beyond the three canonical SCMs considered in the theoretical analysis, we further evaluate CIG under two more complex SCM settings, namely FIIF (\(C\rightarrow S\)) and PIIF (\(C\rightarrow Y\rightarrow S\)) \cite{yaoLearningGraphInvariance2024}. As shown in Table \ref{tab:fiif_piif}, CIG consistently outperforms all baselines, demonstrating that our method generalizes well beyond the canonical SCMs.

\begin{table}[t]
\centering
\label{}
\caption{Performance comparison on FIIF and PIIF motif datasets (\%).}
\label{tab:fiif_piif}
\begin{tabular}{lcccc}
\toprule
Dataset & LECI & iMoLD & LIRS & \textbf{Ours} \\
\midrule
Motif-FIIF & 77.73 & 76.53 & 78.12 & \textbf{81.25} \\
Motif-PIIF & 69.40 & 71.48 & 73.43 & \textbf{79.03} \\
\bottomrule
\end{tabular}
\end{table}

\section{Baselines Details}
\label{apdx:baselines_details}

We adopt the following methods as baselines for comparison:

\textbf{General methods:}

{\textbullet} \textbf{ERM} minimizes the empirical loss on the training set. 

{\textbullet} \textbf{IRM}~\cite{arjovskyInvariantRiskMinimization2020} seeks to find data representations across all environments by penalizing feature distributions that have different optimal classifiers.

{\textbullet} \textbf{Coral}~\cite{sunDeepCORALCorrelation2016} encourages feature distributions consistent by penalizing differences in the means and covariances of feature distributions for each domain.

{\textbullet} \textbf{VREx}~\cite{kruegerOutofDistributionGeneralizationRisk2021} reduces the risk variances of training environments to achieve both covariate robustness and invariant prediction.

\textbf{Graph-specific OOD methods:}

{\textbullet} \textbf{DIR}~\cite{wuDiscoveringInvariantRationales2021} discovers the subset of a graph as invariant rationale by conducting interventional data augmentation to create multiple distributions.

{\textbullet} \textbf{GIL}~\cite{liLearningInvariantGraph2022} employs unsupervised clustering to infer environmental labels and leverages the invariant principle to identify causal subgraphs.

{\textbullet} \textbf{GSAT}~\cite{miaoInterpretableGeneralizableGraph2022} proposes to build an interpretable graph learning method through the attention mechanism and inject stochasticity into the attention to select label-relevant subgraphs. 

{\textbullet} \textbf{CIGA}~\cite{chenLearningCausallyInvariant2022} proposes an information-theoretic objective to extract the desired invariant subgraphs from the lens of causality.

{\textbullet} \textbf{GALA}~\cite{chenDoesInvariantGraph2023} learn the invariant graph representations guided by an ERM-based environment assistant model.

{\textbullet} \textbf{LECI}~\cite{guiJointLearningLabel2023} assume the availability of environment labels, and study environment exploitation strategies for graph OOD generalization.

{\textbullet} \textbf{iMoLD}~\cite{zhuangLearningInvariantMolecular2023} employ environment augmentation techniques to facilitate the learning of invariant graph-level representations.

{\textbullet} \textbf{EQuAD}~\cite{yaoEmpoweringGraphInvariance2024} adopts self-supervised learning to learn spurious features first, followed by learning invariant features by unlearning spurious features.

{\textbullet} \textbf{LIRS}~\cite{yaoLearningGraphInvariance2024} takes an indirect approach by first learning the spurious features and then removing them from the ERM-learned features.

{\textbullet} \textbf{UIL}~\cite{suiUnifiedInvariantLearning2025} jointly exploits structural and semantic invariance by first inferring environments with clustering and then enforcing consistency of stable graph patterns across environments.

{\textbullet} \textbf{PrunE}~\cite{yaoPruningSpuriousSubgraphs2025} proposes a pruning-based paradigm that eliminates spurious subgraphs and encourages the preservation of invariant structures through graph size regularization and probability alignment.

Our selected baselines encompass a diverse array of approaches for tackling graph out-of-distribution (OOD) problems, including state-of-the-art and recently proposed methods. Some approaches such as DisC~\cite{fanDebiasingGraphNeural2022}, OOD-GCL~\cite{liDisentangledGraphSelfsupervised2024}, GOODGAT~\cite{wangGOODATTestTimeGraph2024}, G-Splice~\cite{liGraphStructureExtrapolation2024} DGAT~\cite{guoInvestigatingOutofDistributionGeneralization2024}, et al. are omitted owing to a lack of comparable performance results or available implementation details. Moreover, the baselines we selected already encompass the main research directions of most state-of-the-art graph OOD methods.

\section{Related Work}
\label{apdx_related_work}
\textbf{IRM-based Graph OOD Methods}
To address distribution shifts in graph, many methods adopt the framework of Invariant Risk Minimization~\cite{arjovskyInvariantRiskMinimization2020}. Invariant Risk Minimization (IRM) is designed to enhance generalization across diverse environments by identifying and leveraging invariant features that remain stable and consistent across various data distributions.
Intuitively, data within the same environment group share similar non-critical information, such as image backgrounds and basis graph. It is assumed that the shift between the training and test distributions should be reflected among these environments. Consequently, to tackle generalization challenges in test environments, these methods integrate environment shift information from training environments into neural networks, driving the networks to remain invariant to the shifts between training and test distributions. However, in real-world datasets, environment labels are often unavailable, and manual annotation is prohibitively expensive. Consequently, existing methods typically attempt to infer environment labels based on differences among samples. DIR~\cite{wuDiscoveringInvariantRationales2021} generates distinct interventional distributions by dividing and recombining samples to discover invariant subgraphs. GIL~\cite{liLearningInvariantGraph2022} and OOD-GCL~\cite{liDisentangledGraphSelfsupervised2024} employs unsupervised clustering to infer environmental labels and leverages the invariant principle to identify causal subgraphs. MoleOOD~\cite{yangLearningSubstructureInvariance2022} employs environment inference techniques to facilitate the learning of invariant graph-level representations. GOODHSE~\cite{piaoImprovingOutofDistributionGeneralization2024} try to generate hierarchical semantic environments for each graph and guide the model to learn the diversity of environments within the same hierarchy while maintaining consistency across different hierarchies. 

\textbf{IRM-Free Graph OOD Methods}
Due to reliance on environment labels of IRM, the predicted environment labels may not necessarily align with the real environmental distribution of the dataset. Moreover, recent studies have demonstrated that, in the absence of auxiliary information, it is theoretically impossible to accurately infer the environment from which a sample originates~\cite{linZINWhenHow2022,chenDoesInvariantGraph2023}. Consequently, many graph out-of-distribution generalization methods try to explore IRM-free approaches to address this limitation. 
GREA~\cite{liuGraphRationalizationEnvironmentbased2022} identifies subgraph structures called rationales by environment replacement to create virtual data points to improve generalizability and interpretability.
LECI~\cite{guiJointLearningLabel2023} identifies causal subgraphs by introducing the Label and Environment Causal Independence assumption, which states that causal subgraphs should be independent of environment labels, while non-causal subgraphs should be independent of prediction labels.
iMoLD~\cite{zhuangLearningInvariantMolecular2023} identifies invariant representations by quantifying residual vectors and applying feature perturbation and alignment.
EQuAD~\cite{yaoEmpoweringGraphInvariance2024} and LIRS~\cite{yaoLearningGraphInvariance2024} adopt the Infomax principle to extract causal features.
EQuAD adopts self-supervised learning to learn spurious features first, followed by learning invariant features by unlearning spurious features.
LIRS takes an indirect approach by first learning the spurious features and then removing them from the ERM-learned features.
GSAT~\cite{miaoInterpretableGeneralizableGraph2022} and GOODAT~\cite{wangGOODATTestTimeGraph2024} incorporates graph information bottleneck theory to identify the rationale.
CIGA~\cite{chenLearningCausallyInvariant2022} derives an information-theoretic objective for the featurizer to identify subgraphs that maximally preserve invariant intra-class information across a set of different (unknown) environments.
AIA~\cite{suiUnleashingPowerGraph2023} employs an adversarial augmenter to explore OOD data by generating new environments while maintaining stable feature consistency.
GALA~\cite{chenDoesInvariantGraph2023} learns invariant graph representations guided by an ERM-based environment assistant model.
In addition, several approaches attempt to tackle out-of-distribution generalization from the perspective of data augmentation. DPS~\cite{yuFindingDiversePredictable2022a} constructs multiple label-invariant subgraphs using dedicated generators to train an invariant GNN predictor. LiSA~\cite{yuMindLabelShift2023} generates diverse augmented environments with a consistent predictive relationship and facilitates learning an invariant GNN. G-Splice~\cite{liGraphStructureExtrapolation2024} broadens the sample distribution through linear extrapolation of graph structure and features.
UIL~\cite{suiUnifiedInvariantLearning2025} jointly exploits structural and semantic invariance by first inferring latent environments with an unsupervised clustering algorithm and then enforcing consistency of stable graph patterns across environments while learning environment-invariant representations.
PrunE~\cite{yaoPruningSpuriousSubgraphs2025} proposes a pruning-based paradigm that eliminates spurious subgraphs rather than explicitly selecting invariant ones, encouraging the preservation of invariant structures through graph size regularization and probability alignment.
Although these methods reduce the reliance on manually annotated environments, many of them still depend on strong causal assumptions, auxiliary objectives, or specific information-theoretic criteria.

\end{document}